\documentclass[11pt]{article}
\usepackage[margin=1in]{geometry}
\usepackage{latexsym}

\usepackage{url}
\usepackage[utf8]{inputenc}
\usepackage[T1]{fontenc}
\usepackage{lmodern}
\usepackage{booktabs}
\usepackage{tabularx}
\usepackage{amsfonts}
\usepackage{amsmath}
\usepackage{amsthm}
\usepackage{nicefrac}
\usepackage{microtype}
\usepackage{xcolor}
\usepackage{graphicx}
\usepackage{listings}
\usepackage{adjustbox}
\usepackage{caption}
\usepackage{nicematrix}
\usepackage[round,authoryear]{natbib}
\usepackage[hidelinks]{hyperref}
\hypersetup{
  pdftitle={PoFormer: Recurrent Pointer Addressing for Length Generalization},
  pdfauthor={Entang Wang, Tianze Chang, Michael Hahn}
}

\title{PoFormer: Recurrent Pointer Addressing for Length Generalization}

\author{
Entang Wang\textsuperscript{1}\qquad
Tianze Chang\textsuperscript{2}\qquad
Michael Hahn\textsuperscript{1}\\[0.6em]
\small\textsuperscript{1}Saarland Informatics Campus, Saarland University\\
\small\textsuperscript{2}CISPA Helmholtz Center for Information Security
}
\date{}

\newcommand{\model}{\textnormal{\textsc{PoFormer}}}
\newcommand{\prasp}{\textnormal{\textsc{P-RASP}}}
\newcommand{\ind}{\mathbf{1}}

\newcommand{\readop}{\operatorname{read}}
\newcommand{\emitop}{\operatorname{emit}}
\newcommand{\shift}{\operatorname{p\_shift}}
\newcommand{\jump}{\operatorname{p\_jump}}

\newcommand{\bos}{\texttt{<bos>}}
\newcommand{\sep}{\texttt{<sep>}}
\newcommand{\bottok}{\texttt{<bot>}}
\newcommand{\eos}{\texttt{<eos>}}

\newtheorem{theorem}{Theorem}[section]
\newtheorem{lemma}[theorem]{Lemma}
\newtheorem{assumption}[theorem]{Assumption}
\newtheorem{proposition}[theorem]{Proposition}
\newtheorem{corollary}[theorem]{Corollary}
\newtheorem{definition}[theorem]{Definition}

\begin{document}
\maketitle

\begin{abstract}
Length generalization requires a model trained on short sequences to reuse the same computation on longer inputs. Looped Transformers provide recurrent computation
but do not explicitly retain previously attended locations, making precise
traversal difficult when repeated symbols render content matching ambiguous or
when the next address depends on the current state or retrieved content. We introduce \model{}, a recurrent Transformer whose recurrent state is
factorized into a controller state that carries intermediate computation and
a pointer state that tracks the active memory location. Selected attention heads act as pointer heads that maintain and
update active addresses over the input, enabling local address shifts and global content-conditioned jumps while preserving
content-based retrieval. We formalize this mechanism with \prasp{}, a recurrent pointer extension of RASP, and constructively show that \model{} can simulate \prasp{} programs over finite execution horizons. Across controlled algorithmic tasks, \model{} substantially improves out-of-distribution (OOD) length generalization over standard and looped Transformer
baselines. Its interpretable pointer trajectories reveal stable traversal strategies and
expose local addressing failures such as pointer drift and stalled reads.
Together, these results establish explicit recurrent address state as an
effective inductive bias for length generalization in tasks requiring precise,
stateful addressing.
\end{abstract}

\section{Introduction}
\label{sec:introduction}

\begin{figure}[t!]
    \centering
    \includegraphics[width=0.9\linewidth]{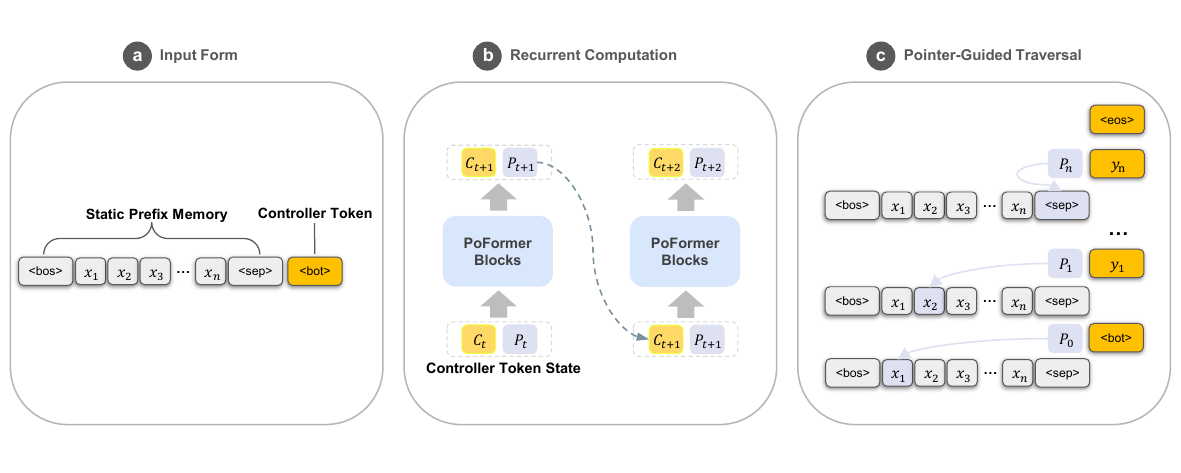}
    \caption{Overview of PoFormer.
(a) The input prefix is processed once during prefilling, while the last token performs recurrent computation.
(b) At each loop step, the PoFormer block updates the intermediate content state \(c_t\) and pointer state \(p_t\), passing \((c_{t+1}, p_{t+1})\) to the next step.
(c) The pointer state tracks where the model reads in the input sequence. The model predicts one output token per recurrent step and stops when it predicts \texttt{<eos>}.}
    \label{fig:main_theme}
\end{figure}

Length generalization (LG) is the ability of a model trained on short sequences to apply the same computation to substantially longer inputs. It tests whether a model has learned an executable procedure rather than a length-specific statistical pattern. Controlled algorithmic tasks and sensitive functions provide a useful testbed for length generalization
\citep{kozachinskiy2026paritysensitivitytransformers,kim2025transformers,
jelassi2024repeat,zhou2024transformers,fan2025looped}. Their solutions typically require repeatedly applying a length-independent transition rule while precisely traversing the input and maintaining intermediate state. Because the target computation may depend on every input position,
even a single addressing or state-update error can invalidate the
entire output. Despite their simple formulations, sensitive function
tasks can be difficult for Transformers to learn even at
in-distribution (ID) lengths, a difficulty linked to sharp loss
landscapes \citep{hahn-rofin-2024-sensitive}.

Sensitive functions and related algorithmic tasks capture several
fundamental capabilities of language models, e.g. faithful copying,
state tracking, and set-based reasoning.
Copying tests the faithful reproduction of source content, such as
preserving codes and factual details in generated text.
Parity isolates state maintenance and tracking in a minimal two-state
setting, providing a simple test of the ability to track changing
states, which is relevant to following events and executing
instructions.
Set-based computation tests membership tracking and the ability to
combine or exclude information: union collects alternatives,
intersection enforces simultaneous conditions, and complement
identifies nonmembers within a specified universe.

Existing approaches use additional computation to improve LG by
decomposing a task into simpler subtasks. This can reduce the
sensitivity of individual updates by limiting their dependence
to a smaller part of the input.
Chain-of-thought (CoT) and scratchpad methods
\citep{huang2025a,bavandpour2025lower,kim2025transformers,li2024chain}
externalize intermediate states, while looped and latent recurrent
Transformers
\citep{geiping2025scaling,jeddi2026loopformer,hao2025training,
merrill2026exact,yu2026spiralformerloopedtransformerslearn}
repeatedly apply shared blocks and propagate intermediate states
through latent representations. However, once each update depends on only part of the input,
a central challenge is remembering which part to read next \citep{ebrahimi2026on,duan2024from}.
Even a simple local state-update rule requires precise attention-based
addressing to retrieve the correct input at each step.
The RASP language perspective \citep{zhou2024what,fan2025looped,yang2024counting,huang2025a}  helps explain this difficulty: operations on
token positions, particularly index arithmetic, can be harder to learn
in a length-generalizing manner than operations on token values. This limitation is particularly evident with repeated symbols, where content matching cannot identify the relevant occurrence \citep{jelassi2024repeat,zhou2024what,huang2025a,fan2025looped}. Thus, even with additional computation and a correct state update rule, a model may fail on longer inputs because its address trajectory drifts, skips positions, or attends to an aliased location.

To address this limitation, we introduce \model{}, which builds on
the ability of looped Transformers to maintain intermediate states
across iterations and adds an explicit addressing channel as a new
inductive bias. It retains standard attention and the last-token update
pattern of next-token prediction (NTP): after one prefix prefill, only
the last token's representation and pointers evolve during recurrence. This separates \emph{what} information is processed from
\emph{where} the computation is performed. Building on this idea, we make the following contributions:

\begin{itemize}
    \item We propose \model{}, a recurrent Transformer architecture
that augments iterative computation with explicit active pointers over the input sequence, addressing the bottleneck of recurrent address control in length
generalization.

    \item We introduce \prasp{}, a formal framework that characterizes
    pointer shifts, content-conditioned jumps, and finite-state controller
    updates, and show how these operations can be realized by \model{}.

    \item We empirically show that \model{} improves
    out-of-distribution (OOD) length generalization across multiple controlled
    algorithmic tasks, while its pointer trajectories expose address-level
    failure modes.
\end{itemize}

\section{Background}
\label{sec:background}

\paragraph{Position and Recurrent State}
Without positional encodings (NoPE), causal structure can supply positional information
\citep{haviv-etal-2022-transformer}; absolute positional embeddings (APE) assign position-specific vectors
\citep{devlin-etal-2019-bert}; relative schemes encode distances or biases
\citep{raffel2020exploring,press2022train,li2024functional}; and rotary positional embeddings (RoPE) rotate
queries and keys by position \citep{su2024roformer}. These schemes do not
explicitly carry the previously accessed address across computation steps.
Looped Transformers reuse a shared block to propagate intermediate state
without increasing parameter count
\citep{dehghani2018universal,geiping2025scaling,jeddi2026loopformer,saunshi2025reasoning},
supporting iterative latent computation
\citep{hao2025training,amos2026latentreasoningsupervisedthinking,wang2026latentchainofthoughtplanningdecoupling,xu2026a}.

\paragraph{RASP and Length Generalization}
RASP describes Transformer computation using elementwise operations,
selectors, and aggregation \citep{weiss2021thinking}. RASP-L restricts these
operations for length stability \citep{zhou2024what}; related frameworks study
counting \citep{yang2024counting,huang2025a} and recurrent execution
\citep{fan2025looped}. These frameworks suggest that length generalization on sensitive tasks
can remain difficult under standard NTP, particularly
when the required positional operations do not admit simple,
length-stable implementations through attention and positional
encodings.
Existing approaches introduce positional anchors
\citep{zhou2024what,ebrahimi2024your,zhou2024transformers,cho2025arithmetic,golowich2025the},
task-specific attention biases or masks
\citep{csordas2022the,duan2024from,zhou2024transformers}, or auxiliary-task
transfer \citep{awasthi2026length,cai2026extrapolation}. RASP-inspired looped models iterate length-stable rules
\citep{fan2025looped, merrill2026exact} through padding and looping.
In particular, $n$-RASP-L \citep{fan2025looped} recurrently updates the full sequence and, where
needed, uses preallocated output slots.
Recent work also demonstrates length generalization in SSMs
through agent with tool use
\citep{malach2026infinity}.
Taken together, these approaches improve length generalization through
changes to input formats, training procedures, attention biases,
or decoding schemes (Appendix~\ref{sec:discussion}). We therefore ask how one architecture can
improve expressivity and length generalization on sensitive tasks while
retaining standard attention and the last-token update pattern of NTP.

\section{Methodology}
\label{sec:method}
\subsection{Overview}
\label{subsec:method_overview}
A sensitive computation can depend on every input position while admitting simple intermediate updates. As an example, Parity depends on every input bit, yet can be computed by sequentially updating a running result. This motivates recurrent computation: the model repeatedly updates an intermediate content state instead of computing the final answer in a single fixed-depth pass.

PoFormer uses a decoder-only Transformer backbone, as in standard language models, and requires no additional encoder. It retains the usual decoder-layer structure, including attention, feed-forward transformations, and residual connections, while introducing recurrent execution and the pointer attention described below. Given a prefix of $L$ tokens, the model input is
$$
x=(x_1,\ldots,x_L,\texttt{<bot>}).
$$
The prefix is processed once during prefilling by the same decoder backbone. Its layer-wise representations are retained for subsequent reads. Let $N$ be the number of layers in the shared decoder module and $M_j^\ell\in\mathbb R^d$ be the retained representation of prefix position $j$ at the input to layer $\ell$, where $\ell=0,\ldots,N-1$. We denote this collection by $M$. These representations remain fixed across loops.

The last token carries the evolving intermediate content state. We write its representation as $c^{t,\ell}\in\mathbb R^d$, where $t$ is the zero-based recurrent-step index and $\ell$ is the layer index; $c^{0,0}$ is initialized with the embedding of the final token \texttt{<bot>}. The initial forward pass ($t=0$) processes the prefix and the last token. Subsequent iterations update only the last token, using the retained prefix representations at the corresponding layers. After traversing the $N$ layers, its state is passed to the next iteration:
$$
c^{t+1,0}=c^{t,N}
$$
We refer to the last token as the recurrent controller, and output tokens are read from its evolving state at decoding checkpoints.

The looped architecture (Figure~\ref{fig:main_theme}) provides a way to retain intermediate results. However, for the parity example, retaining intermediate results alone does not specify which input position should be read next. PoFormer therefore also maintains a pointer state, whose role is described next.

\begin{figure}[t]
    \centering
    \includegraphics[width=0.65\linewidth,trim=105bp 10bp 125bp 12bp,clip]
    {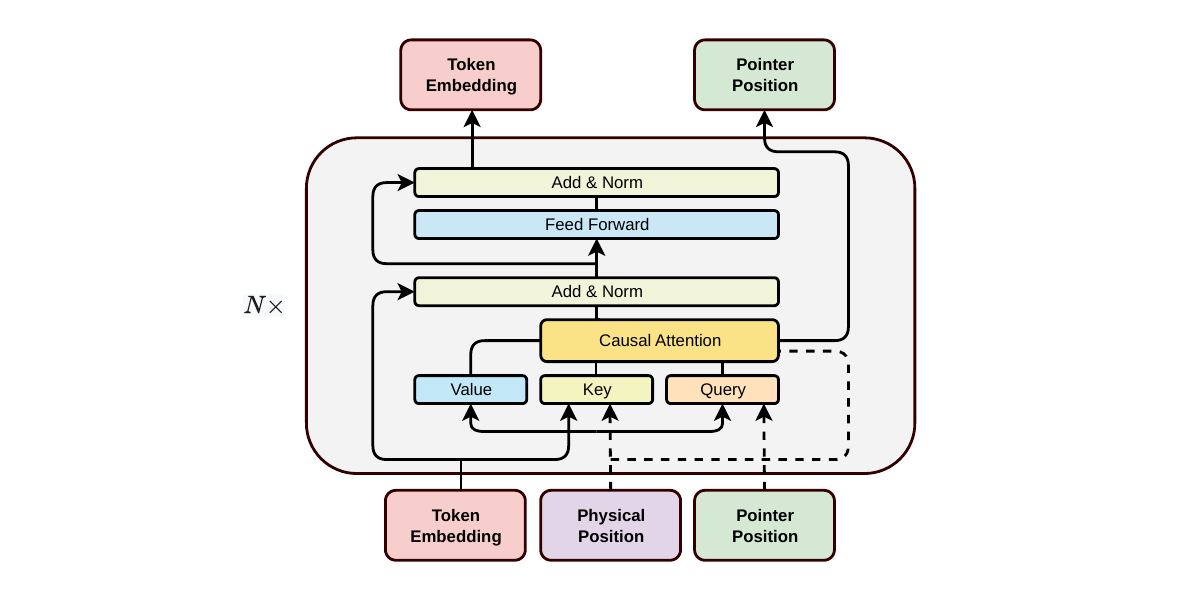}
    \caption{Pointer attention in a PoFormer layer.
    Queries use pointer positions for RoPE, keys use physical positions,
    and values remain content-only. The same attention weights retrieve
    content and update the pointer.}
    \label{fig:poformer_architecture}
\end{figure}

\subsection{Pointer Attention}
\label{subsec:pointer_attention}
\paragraph{Remembering where to read next}
Prior work shows that standard attention can support reliable retrieval through content matching when input tokens are unique \citep{zhou2024what,huang2025a}.
With repeated tokens, however, content matching alone cannot distinguish which occurrence the model should attend to. Positional information can distinguish these occurrences, but the model must also retain its progress as computation proceeds. The physical positions used by standard positional encodings remain fixed across loop iterations and do not themselves record the previously accessed position. We therefore equip standard attention with a pointer state that tracks the reading position across layers and iterations.

For the recurrent last token, let $p_h^{t,\ell}\in\mathbb R$ be the
pointer used by head $h$ at layer $\ell$ and recurrent step $t$.
It records the position selected by the preceding attention operation. The pointer is
initialized at the last token's physical position,
$p_h^{0,0}=r_{L+1}$, where $r_j$ denotes the physical position index of token
$j$. Each attention operation both reads content and updates this
address. Thus, the model carries forward a content state describing
what it has computed and a pointer state describing the position from
which the next attention operation is referenced.

\paragraph{Expressing reusable relative-address rules}
Next, we need to incorporate the pointer position into the attention mechanism to
express translation-invariant addressing rules for length generalization, such as
reading one position to the right of the previous read. We find that RoPE provides a convenient representation for this purpose
\citep{su2024roformer}, as its query--key interaction already encodes
relative positional differences. We therefore replace the query's fixed physical position with the
dynamic pointer position when applying the rotary embedding.
Keys are still rotated according to their fixed physical positions. If $R_p$ is the rotation associated with pointer position $p$, then
$(R_pq)^\top(R_{r_j}k)=q^\top R_{r_j-p}k$.
The positional interaction depends on the displacement $r_j-p$.

\paragraph{Reading content and updating the pointer}
For clarity, we describe attention from the recurrent last token
to the input prefix.\footnote{
For readability, the equations omit the last token's own key and value.
The actual model also permits attention to the last token itself.}
Let $X_j^\ell=M_j^\ell$ for $1\leq j\leq L$.
The projections for head $h$ are
\begin{equation}
\begin{aligned}
    q_h^{t,\ell} &= W_{\ell,h}^{Q}c^{t,\ell} \\
    k_{j,h}^{\ell} &= W_{\ell,h}^{K}X_j^{\ell} \\
    v_{j,h}^{\ell} &= W_{\ell,h}^{V}X_j^{\ell}
\end{aligned}
\label{eq:pointer_qkv}
\end{equation}
Queries therefore come from the current content state. Prefix keys and
values come from the retained representations at the corresponding
layer. In standard RoPE, the query is rotated by its physical token position.
A pointer head $h$ instead uses its active pointer position, while keys retain
their physical positions:
\begin{equation}
    \widetilde q_h^{t,\ell}
    =R_{p_h^{t,\ell}}q_h^{t,\ell},
    \qquad
    \widetilde k_{j,h}^{\ell}
    =R_{r_j}k_{j,h}^{\ell}
    \label{eq:pointer_rope}
\end{equation}
Values are not positionally rotated. With head dimension $d_h$,
the attention score becomes
\begin{equation}
    s_{j,h}^{t,\ell}
    =
    \frac{
        (q_h^{t,\ell})^\top
        R_{r_j-p_h^{t,\ell}}k_{j,h}^{\ell}
    }{\sqrt{d_h}}
    \label{eq:pointer_score}
\end{equation}
For temperature $\tau>0$, attention over the input prefix is
\begin{equation}
    a_{j,h}^{t,\ell}
    =
    \frac{\exp(s_{j,h}^{t,\ell}/\tau)}
    {\sum_{u=1}^{L}\exp(s_{u,h}^{t,\ell}/\tau)}
    \label{eq:pointer_attention}
\end{equation}
The same attention distribution supplies both a content readout and
the next pointer. During training,
\begin{equation}
\begin{aligned}
    z_h^{t,\ell}
    &= \sum_{j=1}^{L}
       a_{j,h}^{t,\ell}v_{j,h}^{\ell},
       \qquad
    p_h^{t,\ell+1}
    &= \sum_{j=1}^{L}
       a_{j,h}^{t,\ell}r_j
\end{aligned}
\label{eq:pointer_update}
\end{equation}
The readout $z_h^{t,\ell}$ is the attention output of head $h$
in the content channel. The pointer update records
the expected physical position, providing a differentiable approximation
to selecting one address during training. At inference, we set $\tau=0.75$
and update the pointer to the highest-attention position:
\begin{equation}
    p_h^{t,\ell+1}=r_{j^\star},
    \qquad
    j^\star=\operatorname*{arg\,max}_{1\leq j\leq L}
    a_{j,h}^{t,\ell}
    \label{eq:pointer_update_inference}
\end{equation}
This discrete transition applies to the pointer; the content readout
remains the attention-weighted sum. The pointer from the final layer
is passed to the next iteration along with the content state:
\begin{equation}
    p_h^{t+1,0}=p_h^{t,N}
    \label{eq:pointer_recurrence}
\end{equation}
During prefilling, the pointers of both the prefix tokens and the
last token are initialized at layer 0 to their respective physical
positions. These pointers are then updated across layers.
After prefilling, the prefix representations and pointers remain fixed,
while subsequent recurrent steps update only the last token's
content state and pointers.
The differentiable pointer update is compatible with FlashAttention-style
kernels \citep{dao2022flashattention}: appending each key's physical
position as one extra value dimension lets the shared attention weights
compute both content and the next pointer in a single attention operation.

\subsection{Pointer, Slave, and Normal Heads}
\label{subsec:head_types}

PoFormer supports three types of attention heads:

\begin{itemize}
    \item \textbf{Pointer heads} maintain independent active pointers and
    update them using Equation~\ref{eq:pointer_update}. They learn the
    address transitions that define the model's traversal policy.

    \item \textbf{Slave heads} share a designated pointer head's position,
    $p_h^{t,\ell}=p_{\pi(h)}^{t,\ell}$, where $\pi(h)$ identifies that head.
    The pairing $\pi$ is specified by the head configuration. The shared
    position supplies the RoPE query origin. Each slave head
    retains independent query, key, and value projections and computes its
    own attention distribution, allowing different read locations relative
    to the same origin.

    \item \textbf{Normal heads} use standard RoPE with physical query and key
    positions. They preserve ordinary Transformer attention for operations
    that do not require recurrent addressing, such as instruction recognition,
    boundary detection, and global content retrieval.
\end{itemize}

\subsection{Output Decoding and Training}
\label{subsec:training}
For a fixed integer $k\geq1$, PoFormer decodes one output token after every
$k$ loop steps; we use $k=1$ unless otherwise specified. For output step
$m=1,2,\ldots$, we read $c^{mk-1,N}$ after the $mk$-th forward pass.
The corresponding output distribution is
\begin{equation}
    P_\theta(y_m\mid M,c^{mk-1,N})
    =
    \operatorname{softmax}(W_U c^{mk-1,N})
    \label{eq:output_distribution}
\end{equation}
Here, $W_U$ projects the content state to vocabulary logits, and $\theta$
denotes the model parameters.

Outputs are readouts of the evolving controller: they are neither appended
to the input nor fed back into recurrent computation. Execution stops at
\texttt{<eos>} or a preset iteration limit. For a target sequence
$y^*=(y_1^*,\ldots,y_T^*)$, we unroll $kT$ steps and minimize
\begin{equation}
    \mathcal{L}_{\mathrm{CE}}
    =-\sum_{m=1}^{T}\log P_\theta(y_m^*\mid M,c^{mk-1,N})
    \label{eq:ce_loss}
\end{equation}
Gradients pass through preceding controller and pointer updates. Unless stated
otherwise, only output symbols are supervised; internal trajectories remain
latent.

\section{P-RASP and the Expressivity of PoFormer}
\label{sec:prasp}

\subsection{P-RASP}
\label{subsec:prasp}
Building on RASP-style descriptions of length-stable computation
\citep{zhou2024what,yang2024counting,fan2025looped},
\emph{Pointer-RASP} (\prasp) describes recurrent computation over
a static prefix using a finite-state controller and pointers whose
positions are maintained and updated across recurrent steps. It retains
elementwise operations, selection, and aggregation, while making the accessed
address an explicit recurrent state.

Its two addressing primitives are $\shift$, which moves a pointer by a fixed
relative offset, and $\jump$, which selects an input location using a
content-dependent predicate. They can express forward and backward scans,
stationary reads, and non-local content-conditioned transitions. Additional
primitives read inputs, update the controller, and emit symbols. Formal
semantics are given in Appendix~\ref{app:prasp_semantics}.

\begin{definition}[P-RASP program]
\label{def:prasp}
A \prasp{} program is a recurrent sequence computation of the form
\begin{equation}
    P
    =
    P_{\mathrm{post}}
    \circ
    \bigl(P_{\mathrm{loop}}\bigr)^{T(L)}
    \circ
    P_{\mathrm{pre}}
    \label{eq:prasp_program}
\end{equation}
where $P_{\mathrm{pre}}$ initializes a static input sequence $M=(M_1,\ldots,M_L)$, a finite controller state $s$, and a collection of
pointers $\mathbf{p}=(p_1,\ldots,p_H)$. Here, $M$ symbolically abstracts
the retained prefix representations $M_j^\ell$, while $s$ abstracts the
last token's intermediate content state $c^{t,\ell}$
(Section~\ref{subsec:method_overview}). The recurrent program
$P_{\mathrm{loop}}$ applies a fixed composition of \prasp{} primitives to
update $s$ and $\mathbf{p}$ while leaving $M$ unchanged, and
$P_{\mathrm{post}}$ decodes the program output. The same recurrent program is
applied for $T(L)$ iterations, where $T(L)$ may depend on the input length.
\end{definition}

\subsection{Expressivity of PoFormer}
\label{subsec:poformer_expressivity}

We next relate PoFormer to the primitives of \prasp{}. The key constructions
show that pointer attention can implement relative address transitions and
content-conditioned jumps. Standard attention readout and a sufficiently
expressive feed-forward module additionally provide input reads, finite-state
controller updates, and output emission. We assume a finite address range in
which the required RoPE displacements are distinguishable, unique attention
targets with positive margins, and sufficiently sharp attention.

\begin{proposition}[Relative pointer shift]
\label{prop:pointer_shift}
For any fixed offset $\Delta\in\mathbb{Z}$, a PoFormer pointer head can
approximate the \prasp{} operation
\begin{equation}
    p_{t+1}
    =
    \shift(p_t,\Delta)
    =
    p_t+\Delta
\end{equation}
arbitrarily accurately, provided that the resulting address is valid and the
required relative displacements are distinguishable within the considered
RoPE range.
\end{proposition}

\begin{proposition}[Content-conditioned pointer jump]
\label{prop:pointer_jump}
Let $\phi_{s_t}$ be a content predicate conditioned on controller state $s_t$
that identifies a unique input position with a positive score margin.
If the positional distortion induced by
RoPE is smaller than this margin over the considered displacement range, then
a PoFormer pointer head can approximate the \prasp{} operation
\begin{equation}
    p_{t+1}
    =
    \jump(M,\phi_{s_t})
\end{equation}
arbitrarily accurately by updating its active pointer to the physical address
of the selected input position.
\end{proposition}

\begin{theorem}[Finite-horizon simulation of P-RASP]
\label{thm:prasp_simulation}
Consider a finite-state \prasp{} program whose pointer operations remain within
a finite RoPE-distinguishable range and whose reads and jumps have unique
targets with positive margins. For every finite execution horizon $T$ and
every $\epsilon>0$, there exists a sufficiently wide and deep PoFormer that
simulates the encoded controller states, pointer trajectories, and output
emissions of the program up to time $T$ with error at most $\epsilon$.
\end{theorem}

\begin{corollary}[Finite-state traversal over static input]
\label{cor:poformer_tasks}
PoFormer can simulate any finite-state algorithm that operates over static input through pointer-based reads, a finite set of relative shifts,
uniquely resolved content-conditioned jumps, and state-dependent updates and
emissions. An algorithm requiring $T(L)$ memory accesses can be realized using
$O(T(L))$ recurrent computation. This class includes sequential, reverse, and
content-linked traversal as well as finite-state accumulation; representative
examples are Duplicate-Token Copy, Prefix Parity, and Shuffled Linked-List Traversal,
each admitting an $O(L)$-step \prasp{} program.
\end{corollary}

Proofs of Propositions~\ref{prop:pointer_shift}--\ref{prop:pointer_jump}
and Theorem~\ref{thm:prasp_simulation} appear in
Appendix~\ref{app:expressivity_proofs}; task programs for
Corollary~\ref{cor:poformer_tasks} appear in
Appendix~\ref{app:prasp_task_programs}. These finite-horizon constructions
establish realizability, not learnability or unbounded generalization by a
single fixed model.

\section{Experiments}
\label{sec:experiments}

\begin{figure}[!t]
    \centering
    \includegraphics[width=0.31\linewidth]
        {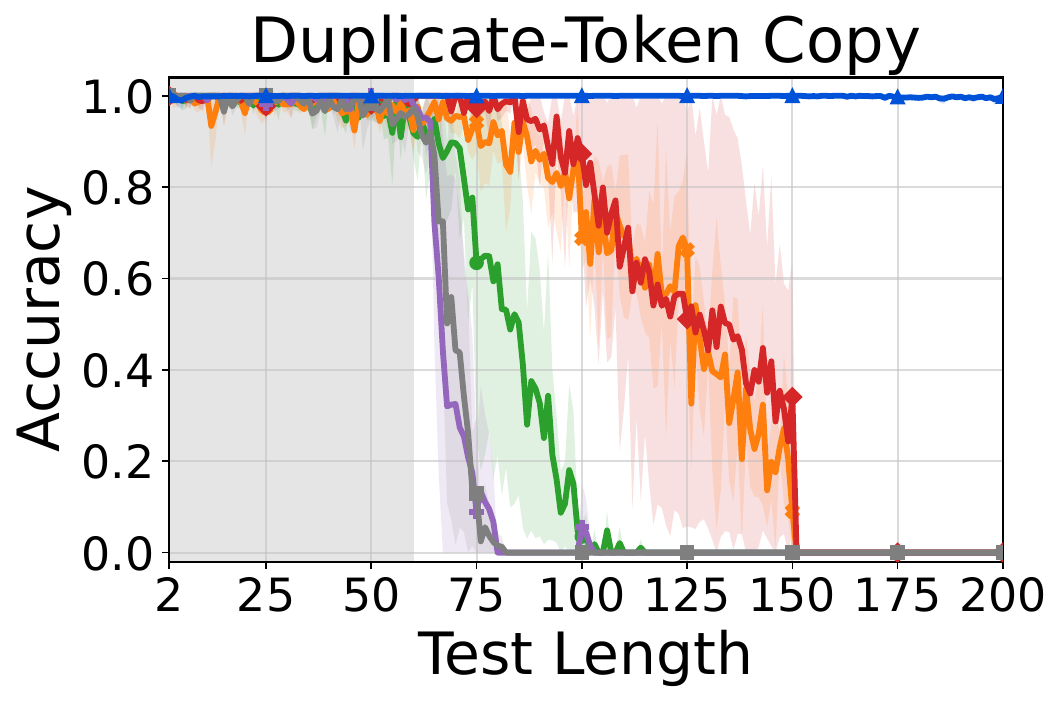}
    \includegraphics[width=0.31\linewidth]
        {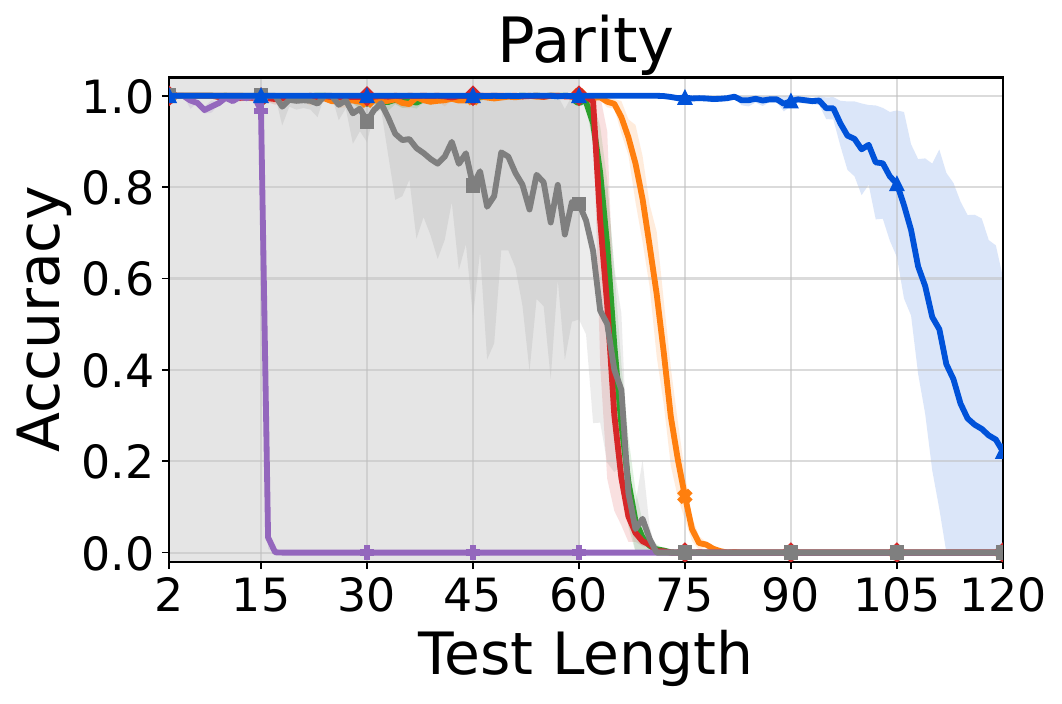}
    \includegraphics[width=0.31\linewidth]
        {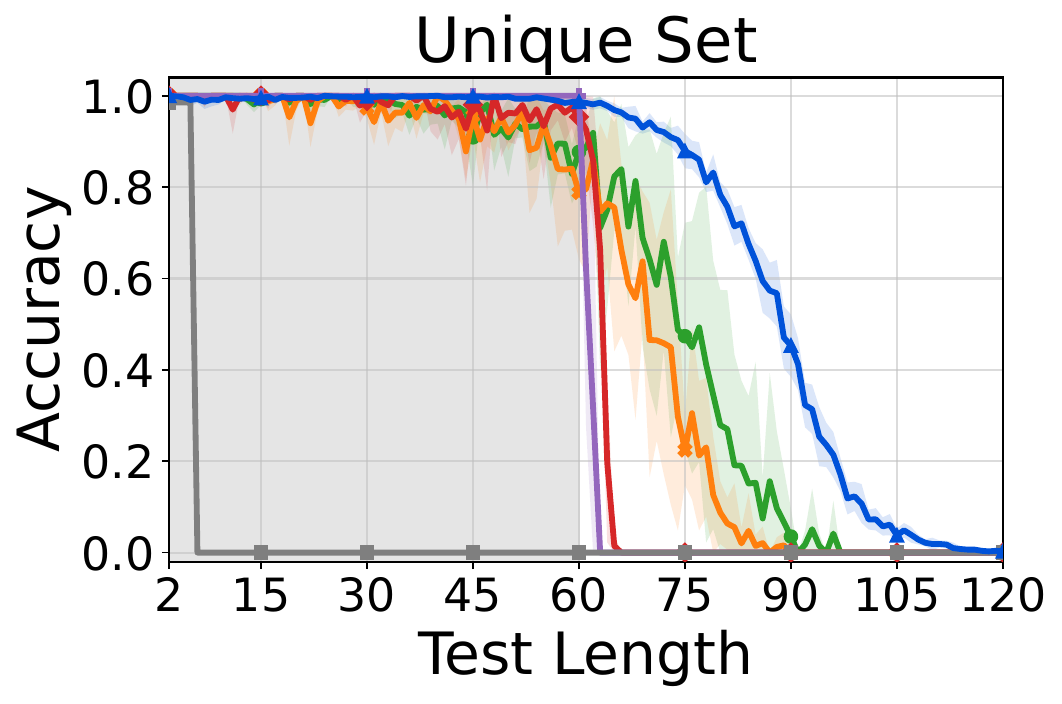}

    \includegraphics[width=0.31\linewidth]
        {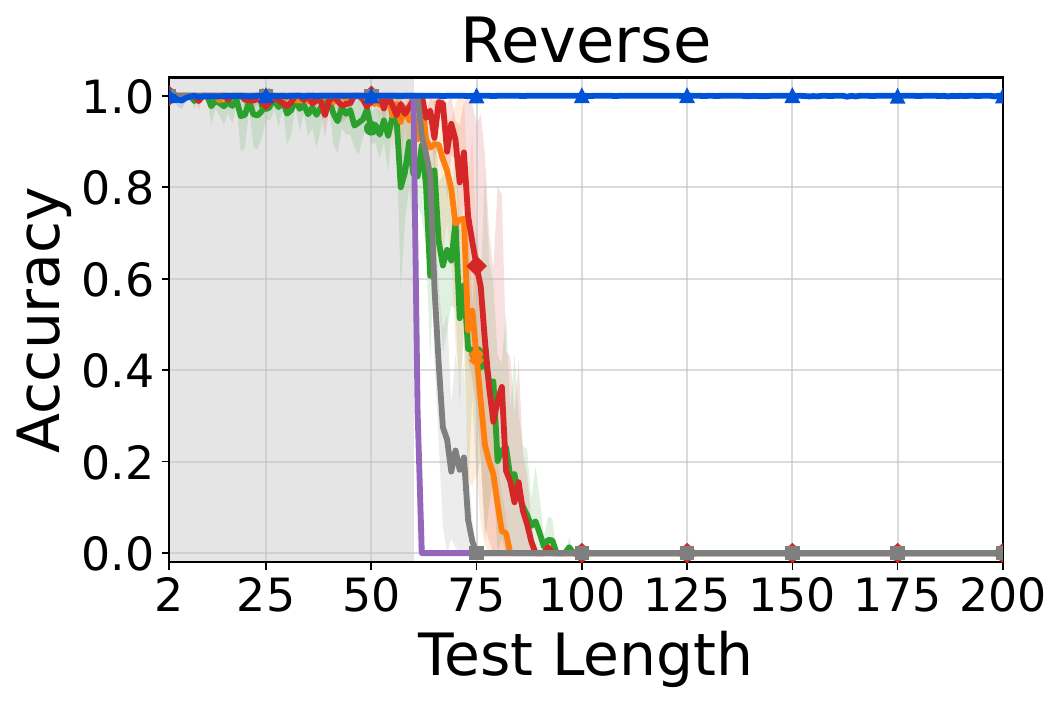}
    \includegraphics[width=0.31\linewidth]
        {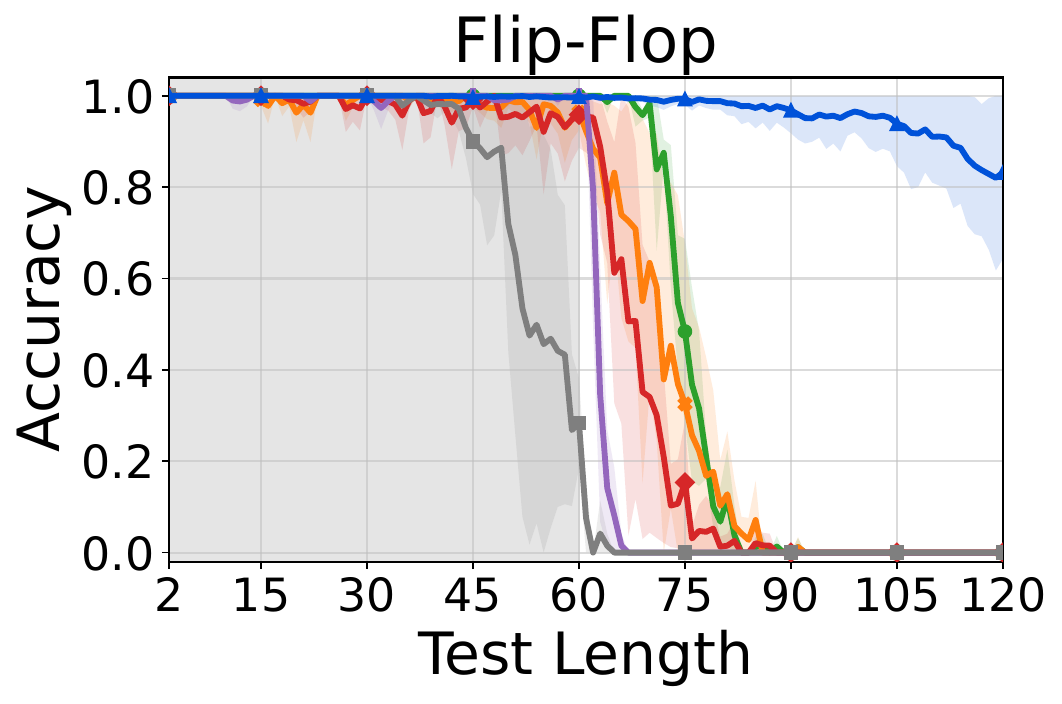}
    \includegraphics[width=0.31\linewidth]
        {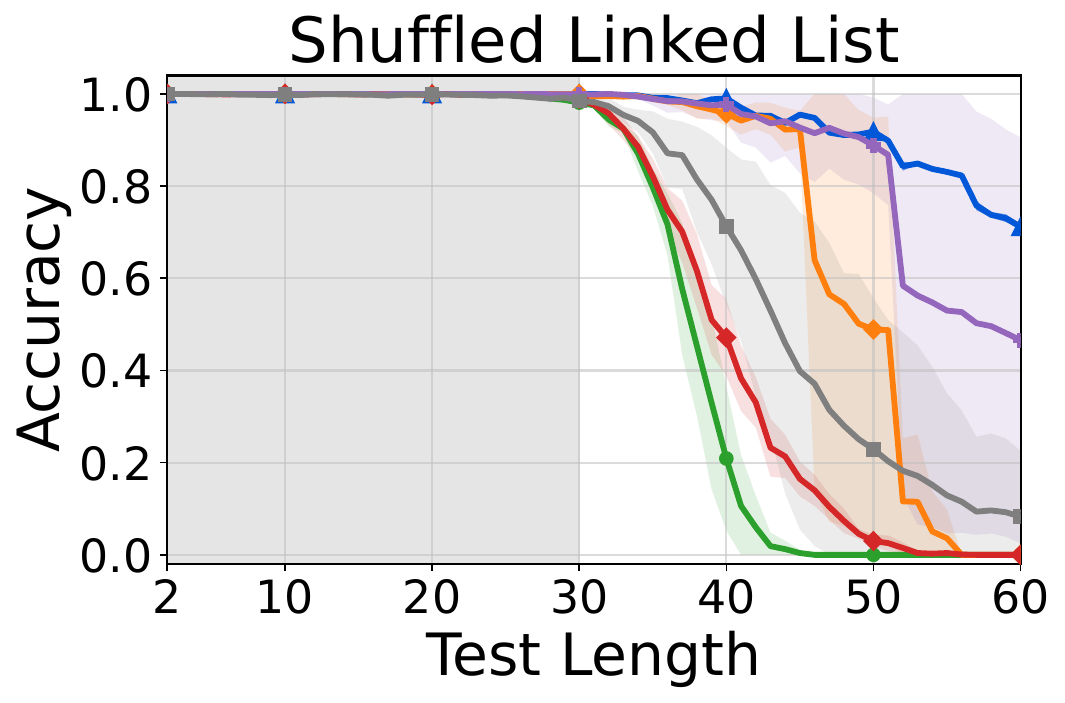}

    \includegraphics[width=0.9\linewidth]
        {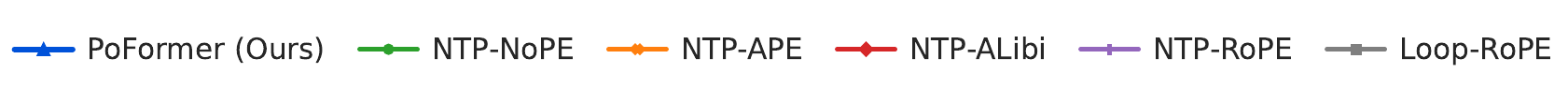}
    \caption{Length generalization on six algorithmic tasks.
    Curves show mean exact-match (EM) accuracy \(\pm\) SD over three seeds;
    gray backgrounds mark training lengths. The baselines use enlarged
    backbones relative to PoFormer for comparable ID performance, except for the scale-matched
    Shuffled Linked-List comparison.}
    \label{fig:basic_task_results}
\end{figure}

\begin{figure}[!t]
\centering
\setlength{\tabcolsep}{2pt}
\begin{tabular}{cc}
\scriptsize Duplicate-Token Copy (ID) &
\scriptsize Duplicate-Token Copy (OOD) \\
\includegraphics[width=0.44\linewidth]
    {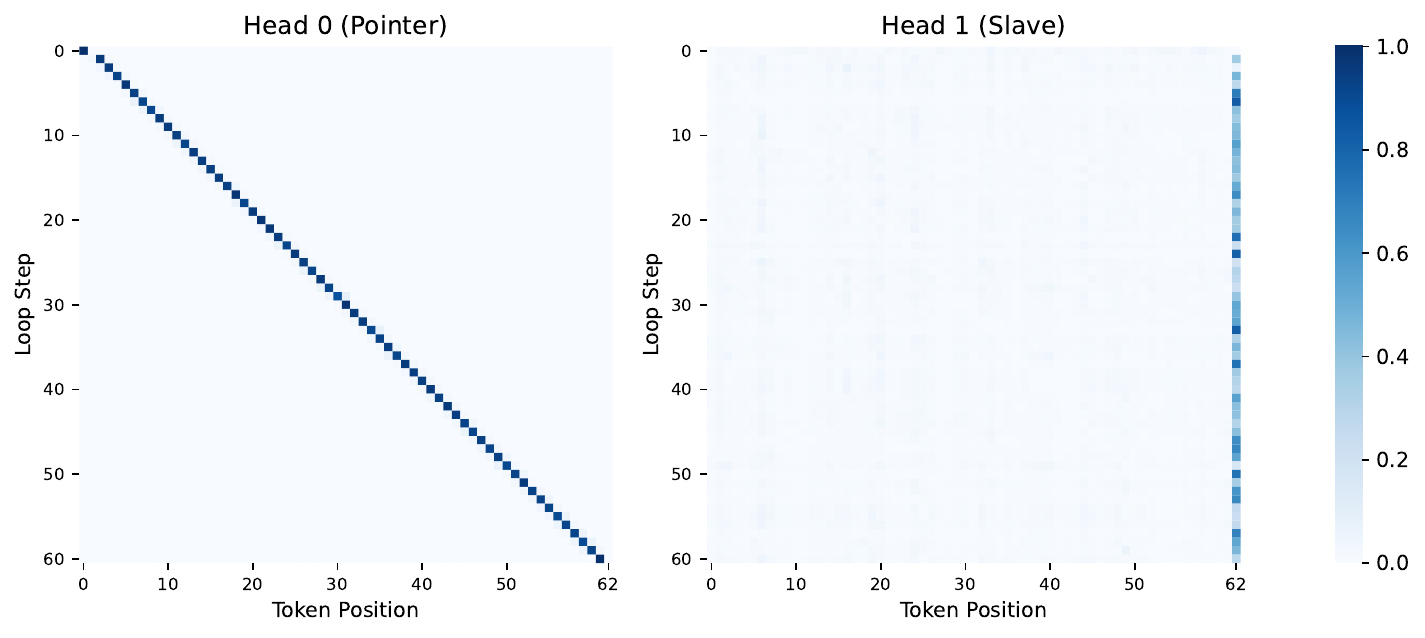}
&
\includegraphics[width=0.44\linewidth]
    {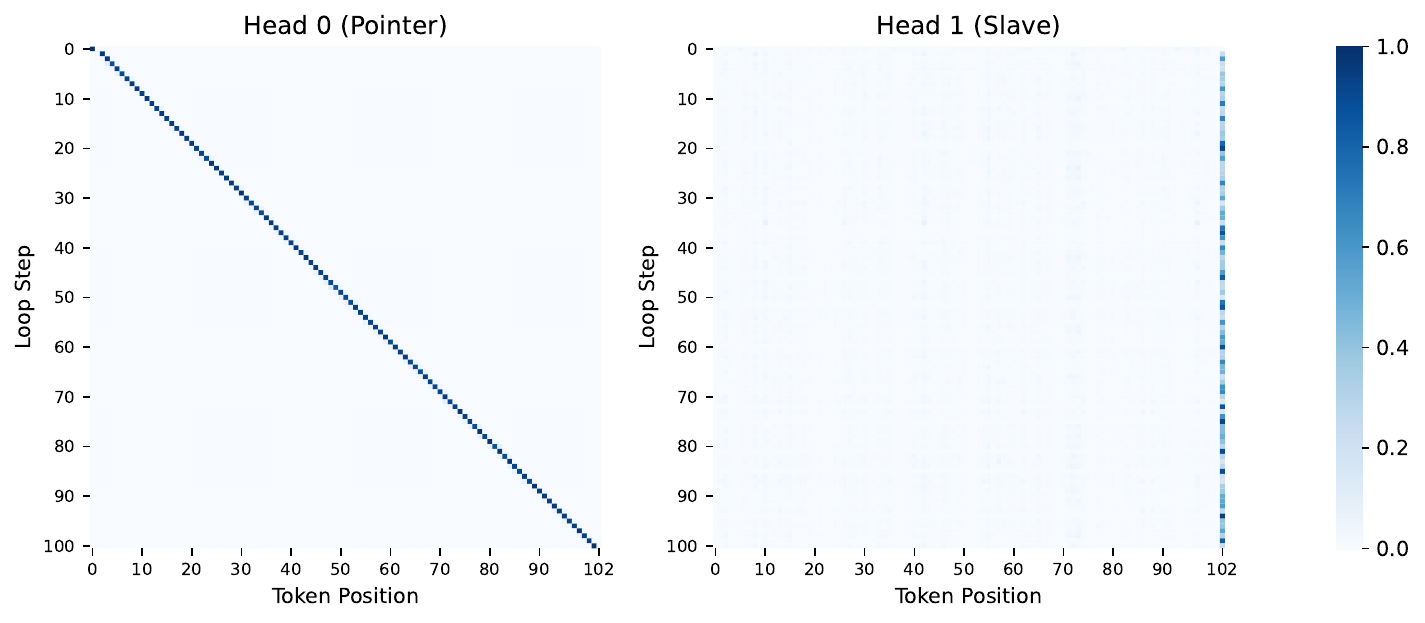}
\\
\scriptsize Reverse (ID) &
\scriptsize Reverse (OOD) \\
\includegraphics[width=0.44\linewidth]
    {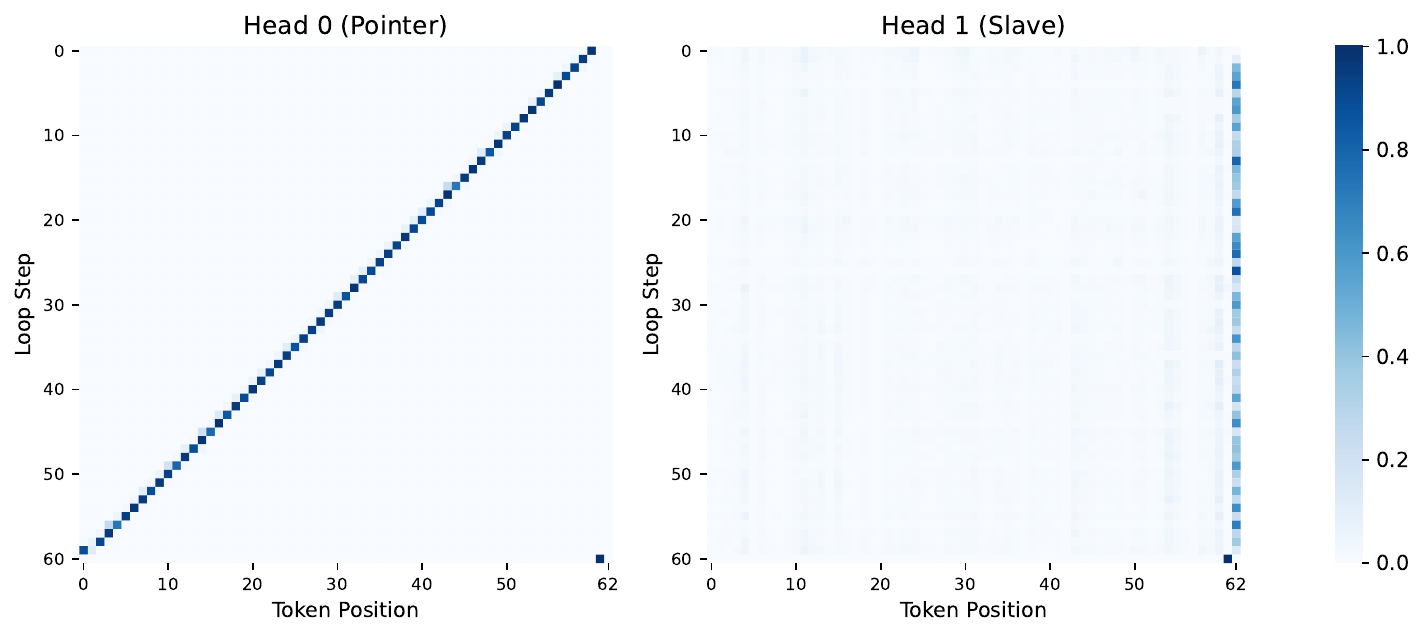}
&
\includegraphics[width=0.44\linewidth]
    {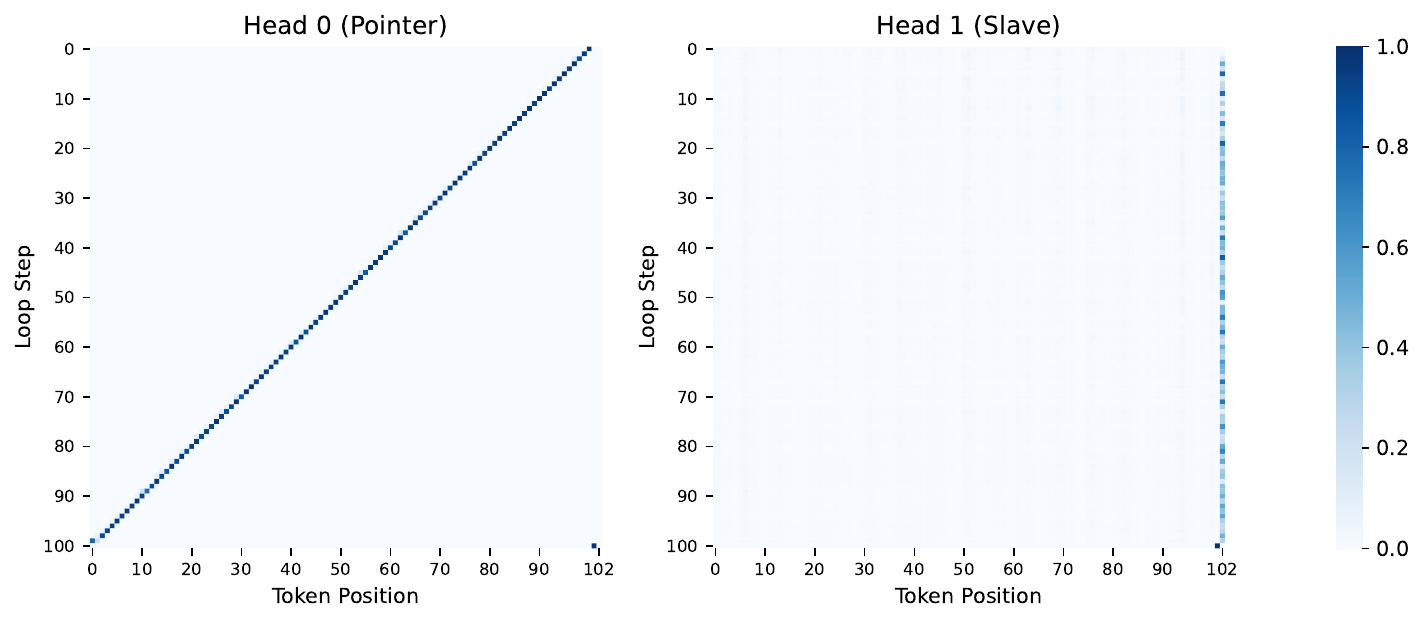}
\end{tabular}
\caption{Pointer attention for forward and backward traversal. Rows denote
tasks and columns compare an in-distribution length \(L=60\) with an OOD
length \(L=100\).
PoFormer spontaneously learns these interpretable traversal
patterns without specific
trajectory supervision.
}
\label{fig:pointer_attention_maps}
\end{figure}

We evaluate whether the addressing mechanisms characterized in
Section~\ref{subsec:poformer_expressivity} can be learned from supervision and
remain stable beyond the training horizon. Our tasks require repeated access
to a static input and isolate complementary aspects of address control:
\textbf{relative traversal}, \textbf{finite-state accumulation}, \textbf{repeated-symbol
disambiguation}, and \textbf{content-conditioned jumps}. We study six common sensitive tasks
using output supervision alone. Additional experiments on two more complex tasks with auxiliary pointer supervision appear in
Appendix~\ref{app:pointer_supervision_details}. Full data-generation procedures, model configurations,
training hyperparameters, and additional results are provided in
Appendix~\ref{app:experimental_details}.

\subsection{Tasks and Experimental Setup}
\label{subsec:experiment_setup}

\paragraph{Tasks}
We evaluate six sensitive algorithmic tasks that isolate different forms of
recurrent address control. \textbf{Duplicate-Token Copy} and \textbf{Reverse} require
constant pointer shifts in opposite directions; \textbf{Parity} and
\textbf{Flip-Flop} combine sequential traversal with finite-state tracking;
\textbf{Unique Set} requires detecting repeated symbols while preserving their
input order; and \textbf{Shuffled Linked List} requires content-conditioned
jumps between non-adjacent inputs. Inputs may contain repeated symbols, preventing the
required positional traversal from being replaced by token-identity matching.
Formal input--output definitions and data-generation configurations are given
in Appendix~\ref{app:task_configurations}.

\paragraph{Baselines}
We compare PoFormer against decoder-only NTP Transformers using NoPE, APE, RoPE \citep{su2024roformer}, and ALiBi
\citep{press2022train}, as well as a weight-shared RoPE Looped Transformer
(Loop-RoPE). Loop-RoPE uses the same decoder-block design, controller-only
recurrence, and decoding procedure as PoFormer. Apart from backbone size
in the enlarged setting, its only architectural difference is the
replacement of pointer attention with standard RoPE attention, without
explicit pointer states. The main comparison uses substantially \textbf{enlarged} baselines to achieve comparable ID performance; the
scale-matched comparison is reported separately in
Appendix~\ref{app:scale_matched_baselines}.

\paragraph{Training and Evaluation}
All models use the same task examples and target output sequences.
Non-looped baselines generate these outputs as autoregressive CoT
sequences, with token-level supervision over the entire target sequence.
Looped models emit the same supervised output sequence across recurrent
steps. For an input of length $n$, both settings use $O(n)$ sequential
decoding or recurrent steps at inference. PoFormer first learns lengths
up to $\frac{1}{3}$ of the training maximum, then expands to the
full range \citep{garg2022what,pouransari2024dataset}.
Baselines gradually expand their training range after reaching a
training-accuracy threshold at every current length; training stops if a
stage exhausts its step budget before reaching the threshold.
All models select checkpoints by mean validation Exact Match across the full
ID length range. Optimization and curriculum settings
appear in Appendix~\ref{app:training_details}.
We evaluate length generalization using sequence-level
\textbf{Exact-Match} accuracy.

\subsection{Main Results}
\label{subsec:basic_results}

\begin{figure}[t]
    \centering
    \includegraphics[width=0.58\linewidth,trim=0bp 0bp 383.586bp 0bp,clip]
        {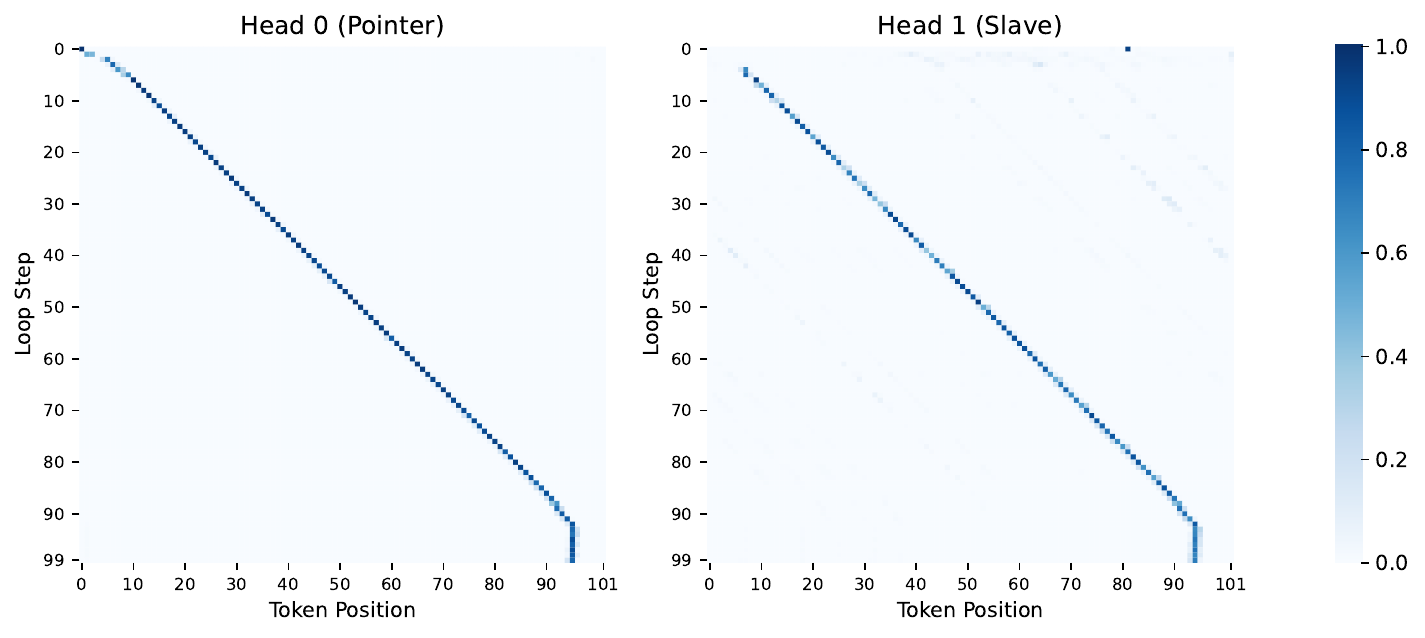}
    \caption{Pointer-head attention in a failed Prefix Parity execution
    at $L=100$. The dominant diagonal persists, but attention drifts near
    the beginning and the read position stalls near the end. Such local
    addressing errors can corrupt the
    running parity state.}
    \label{fig:parity_failure}
\end{figure}

\paragraph{Length generalization}
Across six sensitive algorithmic tasks, PoFormer exhibits substantially
stronger length generalization than the baselines, including larger-scale
models (Figure~\ref{fig:basic_task_results}). For example, APE and ALiBi
generalize beyond the training range on Duplicate-Token Copy, but their accuracy declines
rapidly as test length further increases. Their generalization is
task-specific, whereas PoFormer shows more consistent length
generalization across forward, backward, and content-dependent traversal
patterns. Appendix~\ref{app:scale_matched_baselines}
provides complementary scale-matched comparisons, while
Appendix~\ref{app:pointer_supervision_details} explores tasks requiring more complex addressing patterns, like Bidirectional
Copy and Binary Addition with auxiliary pointer supervision.

\paragraph{Learned traversal}
Figure~\ref{fig:pointer_attention_maps} connects these results to PoFormer's reads. Copy and Reverse exhibit forward and backward diagonals
at both ID length $L=60$ and OOD length $L=100$, consistent with the
relative transitions $p_{t+1}=p_t+1$ and $p_{t+1}=p_t-1$ in \prasp{}.
These persistent geometries support reuse of relative traversal rules.
The trajectories emerge under output-only supervision.
Complete layer-wise maps appear in
Appendix~\ref{app:additional_attention_maps}.

\paragraph{Why extrapolation fails}
Figure~\ref{fig:parity_failure} presents a failed Prefix Parity case
at $L=100$. Its interpretable pointer trajectory reveals local
addressing failures: attention drifts near the beginning and the read
position stalls near the end. Although the learned diagonal pattern
largely persists, the task's sensitivity means that a single incorrect
read can corrupt the running parity and invalidate sequence-level exact
match. One possible explanation concerns RoPE: prior work observes that
attention heads can rely on a few dominant dimensions, with weak
low-frequency components shortening the effective positional range
\citep{du2026ropedistinguishespositionstokens}. When test lengths exceed
the wavelengths used for addressing, recurring rotary phases can give
distant positions similar attention scores, potentially causing
addressing drift.

Appendix~\ref{app:language_modeling_details} reports a supplementary
pretraining experiment assessing compatibility with language modeling.

\section{Conclusion}

Length-generalizing computation requires knowing both \emph{what} has
been computed and \emph{where} execution currently is. Intermediate
states retain results across iterations; address states determine which
input position supplies the next update. Looped Transformers offer
strong expressive capacity, but this alone does not ensure reliable
addressing on longer inputs. \model{} adds a lightweight inductive bias
through pointer attention, separating address tracking from content
updates. \prasp{} formalizes scans, jumps,
and finite-state updates as recurrent pointer programs. Across sensitive algorithmic tasks requiring different addressing patterns, this design improves length generalization
and yields interpretable pointer trajectories that help localize
addressing failures.

\label{main-end}
\clearpage

\section*{Limitations}
\label{sec:limitations}
PoFormer inherits the limitations of RoPE, whose positional distinctions
can become unreliable over long ranges
\citep{du2026ropedistinguishespositionstokens}. Our expressivity guarantees
are therefore restricted to finite RoPE-distinguishable ranges and do not
establish unbounded length generalization. Learning complex addressing
patterns also remains challenging: the advanced tasks studied here require
auxiliary pointer-trajectory supervision beyond output-token supervision.
This work focuses on the expressivity and learnability of looped
Transformers with pointer attention on sensitive algorithmic tasks.
Its effectiveness on natural-language tasks requires further investigation;
the supplementary language-modeling experiment assesses compatibility
rather than improved length generalization.

\bibliographystyle{plainnat}
\bibliography{references}

\clearpage
\appendix

\section{Discussion}
\label{sec:discussion}
Our results support the hypothesis that traversal-based length generalization
requires not only recurrent computation, but also a persistent mechanism for
controlling where that computation takes place. Standard and looped
Transformers can propagate intermediate computational states, yet must encode
the currently relevant memory location implicitly in their hidden
representations. PoFormer separates these roles: the controller carries
computational state, while explicit pointers maintain and update address
state. The learned attention trajectories and the \prasp{} analysis provide
complementary evidence for this interpretation, showing that traversal tasks can be expressed as
repeated memory reads followed by learned address transitions.

\paragraph{Relation to positional anchors}
Anchor and landmark methods convert positional addressing into content
matching by inserting distinguishable markers into the input
\citep{zhou2024what,ebrahimi2024your,zhou2024transformers,
cho2025arithmetic,golowich2025the}. These methods can provide highly reliable
addresses when suitable markers are available, but they intrusively modify the input representation and the number of unique anchors is constrained by the
vocabulary and task format. PoFormer instead places the addressing bias inside
the architecture and can repeatedly update an address without requiring a
unique token at every location.

\paragraph{Relation to biased attention structure}
Task-specific attention masks and positional biases directly favor a known
predecessor, successor, or relative offset
\citep{csordas2022the,duan2024from}. Such mechanisms can be stable,
sample-efficient, and highly interpretable when the desired traversal rule is fixed in advance.
PoFormer does not prescribe a particular transition: the same pointer
mechanism can learn forward and backward shifts, controller-dependent choices,
and content-conditioned non-local jumps. This flexibility comes at the cost of
having to discover the appropriate traversal policy through optimization.

\paragraph{Relation to auxiliary-task transfer}
Auxiliary-task approaches first learn an attention transition on a simpler or
less expensive task and then transfer it to the target problem
\citep{awasthi2026length,cai2026extrapolation}. They can be effective when a
well-matched auxiliary task is available, but depend on identifying such a
task and designing an appropriate transfer procedure. PoFormer can learn the
basic traversal tasks directly from their output sequences; nevertheless, our
advanced tasks show that difficult address policies may still benefit from
additional explicit trajectory supervision.

\paragraph{Relation to length-generalizing looped Transformers}
The length-generalizing looped Transformer of \citet{fan2025looped}
pre-allocates padding tokens, applies recurrent computation to all token
states, and uses a prespecified iteration schedule. PoFormer instead uses NTP-style last-token updates: it prefills the input
once, retains the prefix representations, and updates only the last token
and its pointers during recurrence. It emits one token at each decoding
checkpoint and terminates by predicting \texttt{<eos>}, without preallocated
output slots.
The two approaches nevertheless provide different inductive biases. Updating
all token positions in parallel is particularly effective for tasks such as
Binary Addition, whereas PoFormer's sequential pointer-based formulation
requires auxiliary trajectory supervision to reliably learn this task in our
experiments.

\paragraph{Relation to Pointer- and Address-Based Neural Networks}
PoFormer is related to prior pointer- and address-based neural architectures,
including Neural Turing Machines \citep{neuralturingmachine}, Pointer Networks \citep{vinyals2015pointer}, NRAM \citep{neuralrandomaccess}, and more recent
pointer-augmented memory models \citep{le2024plug}.
\citet{malach2026infinity} also demonstrate length generalization in state
space models trained on interactive tool-use trajectories, with external
memory tools executing explicit pointer moves and reads.
However, our goal is not to replace the
Transformer with a separate or external memory architecture, but to augment the existing
attention mechanism with an explicit recurrent address state. In PoFormer,
the static input prefix remains the memory accessed by ordinary Transformer
attention, while pointer states modify the positional geometry of selected
attention heads and are updated through the same attention distributions used
for content retrieval. The resulting inductive bias therefore differs from
architectures in which addressing is implemented through a dedicated external
memory interface or task-specific pointer module: PoFormer preserves the
standard attention pathway for content-based retrieval while adding explicit
control over where that retrieval is performed.

This distinction is also reflected empirically. On Shuffled Linked-List
Traversal, successful execution requires content-conditioned retrieval of
non-adjacent memory records, showing that pointer attention does not reduce
the model to purely positional traversal. At larger scale, the language-modeling
experiment shows no material degradation in validation perplexity or the
evaluated long-context QA tasks relative to a matched Standard Transformer.
We therefore view PoFormer as an attention-compatible augmentation that adds
an explicit addressing inductive bias while largely preserving the
content-based modeling capabilities of standard attention, rather than as a
fundamentally separate neural-memory architecture.

\section{Formal Definition and Semantics of P-RASP}
\label{app:prasp_semantics}

This appendix defines the state space and operational semantics of \prasp{}.
Following RASP and its length-generalization-oriented variants
\citep{weiss2021thinking,zhou2024what,yang2024counting,huang2025a}, \prasp{}
represents intermediate sequence values as sequence operations
(\emph{s-ops}) over an input sequence of length \(L\). It retains three
standard classes of RASP-style operations: elementwise transformations apply a function
independently at each position; selectors construct a binary relation between
query and key positions using a predicate; and aggregations collect the values
chosen by a selector. These operations are used to preprocess the input,
construct content predicates, and compute input readouts.

\prasp{} extends this sequence-computation interface with a finite recurrent
controller and persistent pointer variables over a fixed input sequence. The
$\shift$ primitive applies a position-independent relative displacement to a
pointer, whereas $\jump$ uses a RASP-style content selector and aggregates the
selected position as the pointer's next address. The $\readop$ operation
selects and aggregates the input value at the current address, after which
$\operatorname{update}$ and $\emitop$ apply elementwise finite-state
transformations to update the controller and produce an output. Thus, the
standard RASP operations determine \emph{what} is selected or computed, while
the new pointer primitives preserve and update \emph{where} recurrent
computation proceeds.

The definitions below specify the recurrent state, content operations,
and pointer extensions of \prasp{}. Its relationship to PoFormer is
established separately by the simulation results in Section~\ref{subsec:poformer_expressivity}.

\subsection{Program State}
\label{app:prasp_state}

A \prasp{} program operates on a fixed input sequence, a recurrent
content state, and one or more recurrent pointer states. These are symbolic
counterparts of the retained prefix representations, the last token's
intermediate content state, and its pointers in
Section~\ref{subsec:method_overview}.

\paragraph{Fixed input sequence}
Let
\begin{equation}
    M=(M_1,\ldots,M_L),
    \qquad M_i\in\Sigma,
\end{equation}
be an input sequence of length $L$, where $\Sigma$ is the input alphabet. Each
input entry $M_i$ is associated with a physical address
\begin{equation}
    r_i=i,
    \qquad i\in[L]:=\{1,\ldots,L\}.
\end{equation}
The input sequence is initialized before recurrent execution and is not
modified by the loop program. In PoFormer, this corresponds to retaining
the prefix representations $M_j^\ell$ produced during prefilling and
reusing them across iterations. The symbolic entry $M_i$ abstracts the
information available at prefix position $i$ across decoder layers.

Although we write $M_i\in\Sigma$ for simplicity, an input entry may contain
multiple symbolic fields, such as a token identity, a delimiter indicator, a
key, or a value. These fields can be extracted and transformed using the
elementwise operations inherited from RASP-style languages.

\paragraph{Controller (content) state}
At recurrent step $t$, the program maintains an intermediate content state
\begin{equation}
    s_t\in\mathcal{S},
\end{equation}
where $\mathcal{S}$ is a finite state space. The controller records
non-positional information required by the algorithm, such as a parity bit, a
traversal phase, an output mode, or a finite collection of flags.

The symbolic state $s_t$ abstracts the last token's continuous intermediate
content state $c^{t,\ell}$ in PoFormer. We retain the term \emph{controller}
for the last token, as in Section~\ref{subsec:method_overview}. Different
elements of $\mathcal{S}$ correspond to distinguishable regions or
representations in its hidden-state space.

\paragraph{Pointer state}
In the single-pointer setting, the active address at recurrent step $t$ is
\begin{equation}
    p_t\in[L].
\end{equation}
With $H$ pointers, the address state is
\begin{equation}
    \mathbf{p}_t
    =
    \left(
        p_t^{(1)},\ldots,p_t^{(H)}
    \right)
    \in[L]^H.
\end{equation}
Each pointer identifies one currently active input position. Unlike a static
positional selector, the pointer is part of the recurrent program state and
therefore persists across loop iterations. It provides the symbolic
counterpart of the dynamic pointer position $p_h^{t,\ell}$ in
Section~\ref{subsec:pointer_attention}.

A complete \prasp{} configuration is consequently
\begin{equation}
    \mathcal{C}_t
    =
    \left(
        M,s_t,\mathbf{p}_t
    \right).
    \label{eq:prasp_configuration}
\end{equation}
The recurrent loop leaves $M$ unchanged while updating $s_t$ and
$\mathbf{p}_t$.

\subsection{Reading and Controller Computation}
\label{app:prasp_controller_operations}

Before updating its state, the program may retrieve values from the input
positions addressed by its pointers.

\paragraph{Read}
For a single pointer, the read operation is
\begin{equation}
    \readop(M,p_t)=M_{p_t}.
    \label{eq:prasp_read}
\end{equation}
With $H$ pointers, the joint readout is
\begin{equation}
    x_t
    =
    \readop(M,\mathbf{p}_t)
    =
    \left(
        M_{p_t^{(1)}},
        \ldots,
        M_{p_t^{(H)}}
    \right).
    \label{eq:prasp_multi_read}
\end{equation}
Elementwise transformations and aggregation operations may subsequently be
applied to these values. The read operation therefore specifies the addressed
input entries, rather than prescribing a particular representation of their
contents.

The distinction between an address and a read value is important. The pointer
$p_t^{(h)}$ records \emph{where} head $h$ is located, whereas
$M_{p_t^{(h)}}$ specifies \emph{what} is stored at that position. Two input
positions may contain identical symbols while still being distinguished by
their pointer addresses.

\paragraph{Controller update}
The controller is updated using its current state and the retrieved input
values:
\begin{equation}
    s_{t+1}
    =
    \operatorname{update}(s_t,x_t),
    \label{eq:prasp_state_update}
\end{equation}
where
\begin{equation}
    \operatorname{update}:
    \mathcal{S}\times\Sigma^H\rightarrow\mathcal{S}
\end{equation}
is a finite-state transition function. If input entries contain structured
fields, the domain $\Sigma^H$ may be replaced by the corresponding finite
readout domain.

This operation covers computations such as toggling a parity state, recording
whether a boundary has been encountered, or selecting the next phase of a
multi-stage traversal. It does not itself modify the pointer addresses.

\paragraph{Emit}
At an output checkpoint, the program produces a symbol using an emission
function
\begin{equation}
    y_t
    =
    \emitop(s_t,x_t),
    \qquad
    \emitop:
    \mathcal{S}\times\Sigma^H
    \rightarrow
    \Gamma,
    \label{eq:prasp_emit}
\end{equation}
where $\Gamma$ is the output alphabet. The emission may depend only on the
controller state, only on a retrieved value, or on both. Emission does not
modify the fixed input sequence and does not append the predicted symbol to it.

The emission operation need not be applied at every recurrent iteration. For
a PoFormer that decodes one token every $k$ loop steps, it is evaluated only at
iterations $t\in\{k-1,2k-1,\ldots\}$ under the zero-based indexing in
Section~\ref{subsec:training}.

\subsection{Pointer-Update Primitives}
\label{app:prasp_pointer_primitives}

The principal extension introduced by \prasp{} is that selection may depend on
a persistent address state. Pointer dynamics are expressed through two
primitive operations: a translation-invariant relative shift and a
content-conditioned jump.

\subsubsection{Constant Relative Shift}
\label{app:prasp_shift}

For a constant integer offset $\Delta\in\mathbb{Z}$, the shift primitive is
defined as
\begin{equation}
    \shift(p_t,\Delta)
    =
    p_t+\Delta.
    \label{eq:prasp_shift}
\end{equation}
The offset $\Delta$ is independent of the current address $p_t$. Consequently,
applying the same primitive at different input positions produces the same
relative displacement:
\begin{equation}
    \shift(p+a,\Delta)
    =
    \shift(p,\Delta)+a
\end{equation}
whenever both sides are valid input addresses. The operation is therefore
translation-invariant.

Typical instances include
\begin{align}
    \shift(p_t,+1) &= p_t+1,
    &&\text{forward traversal},\\
    \shift(p_t,-1) &= p_t-1,
    &&\text{backward traversal},\\
    \shift(p_t,0) &= p_t,
    &&\text{stay}.
\end{align}
Offsets with $|\Delta|>1$ represent fixed-stride traversal.

A single invocation of $\shift$ uses a fixed constant $\Delta$. A program may
nevertheless contain multiple shift primitives and use its finite controller
state to select which one is applied. For example, one controller state may
invoke $\shift(\cdot,+1)$ and another may invoke $\shift(\cdot,-1)$. Thus, the
choice of operation may be state-dependent even though each individual shift
remains position-independent.

The primitive is defined only when
\begin{equation}
    p_t+\Delta\in[L].
    \label{eq:prasp_shift_validity}
\end{equation}
Clipping, circular wrapping, and reflection at the input boundary are not
implicitly included in $\shift$. If such behavior is required, it must be
specified explicitly using controller transitions, boundary predicates, or a
jump to a distinguished boundary location. This convention prevents the
primitive from introducing an unstated boundary-specific inductive bias.

\subsubsection{Content-Conditioned Jump}
\label{app:prasp_jump}

Whereas $\shift$ moves relative to the current address, $\jump$ selects a new
address by matching a predicate against the input sequence. Let
\begin{equation}
    \phi:
    \Sigma\times\mathcal{S}\times[L]\times[L]
    \rightarrow
    \{0,1\}
\end{equation}
be a selection predicate. For a candidate input entry $M_i$, the value
\begin{equation}
    \phi(M_i,s_t,p_t,r_i)
\end{equation}
may depend on its content, the current controller state, the current pointer,
and the candidate's physical address. The jump primitive is defined by
\begin{equation}
    \jump(M,s_t,p_t,\phi)
    =
    r_{i^*},
    \label{eq:prasp_jump}
\end{equation}
where $i^*$ is the unique index satisfying
\begin{equation}
    \phi(M_{i^*},s_t,p_t,r_{i^*})=1.
    \label{eq:prasp_jump_unique}
\end{equation}

Unlike a shift, the displacement produced by a jump need not be constant:
\begin{equation}
    \jump(M,s_t,p_t,\phi)-p_t
\end{equation}
may vary with the input contents and the current program state. The operation
can therefore express non-local transitions that cannot be represented by a
single fixed relative offset.

For example, resetting a pointer to a unique beginning-of-sequence token can
be written using
\begin{equation}
    \phi_{\mathrm{bos}}(M_i,s_t,p_t,r_i)
    \equiv
    \ind[M_i=\bos].
\end{equation}
Similarly, if each input entry contains a key--value pair
$M_i=(k_i,v_i)$ and the controller stores a target key $q_t$, a linked-list
transition can use
\begin{equation}
    \phi_{\mathrm{key}}(M_i,s_t,p_t,r_i)
    \equiv
    \ind[k_i=q_t].
\end{equation}
The resulting jump moves the pointer to the input entry whose key matches the
query stored in the controller.

The uniqueness requirement in
Equation~\ref{eq:prasp_jump_unique} makes the symbolic operation
deterministic. If multiple locations satisfy a predicate, the program must
supply an additional selection rule, such as choosing the first or last
matching position. Alternatively, the matching symbol can be paired with a
unique identifier. If no candidate or more than one candidate is selected and
no tie-breaking rule is specified, $\jump$ is undefined.

Although the general notation permits dependence on $p_t$ and $r_i$, common
content-conditioned jumps use the simpler predicate
\begin{equation}
    \phi(M_i,s_t),
\end{equation}
which selects a target using only its content and the controller state.
Writing $\phi_{s_t}(M_i)=\phi(M_i,s_t)$ gives the shorthand
$\jump(M,\phi_{s_t})$ used in Section~\ref{subsec:poformer_expressivity}.
Pointer-dependent predicates are useful when the admissible target is defined
relative to the previously visited location.

\subsubsection{Multiple Pointers}
\label{app:prasp_multiple_pointers}

For $H$ pointers, each pointer may be updated independently:
\begin{equation}
    p_{t+1}^{(h)}
    =
    \Psi_h
    \left(
        M,s_t,\mathbf{p}_t,x_t
    \right),
    \qquad h\in[H],
    \label{eq:prasp_pointer_update}
\end{equation}
where $\Psi_h$ is instantiated by a shift, a jump, or a finite composition of
pointer primitives. Different pointers may serve different algorithmic roles;
for example, one may traverse the input while another records an output
boundary or follows a linked-list chain.

The number of pointers $H$ is fixed by the program and does not grow with the
input length. Therefore, pointers provide a fixed-dimensional recurrent
address state rather than an input-length-sized writable memory.

\subsection{Semantics of a Recurrent Step}
\label{app:prasp_loop_semantics}

A recurrent \prasp{} step first reads the locations addressed by the current
pointers and then updates the controller and address states. Using simultaneous
update semantics, one loop iteration is
\begin{align}
    x_t
    &=
    \readop(M,\mathbf{p}_t),
    \label{eq:prasp_step_read}\\
    y_t
    &=
    \emitop(s_t,x_t),
    \label{eq:prasp_step_emit}\\
    s_{t+1}
    &=
    \operatorname{update}(s_t,x_t),
    \label{eq:prasp_step_controller}\\
    p_{t+1}^{(h)}
    &=
    \Psi_h(M,s_t,\mathbf{p}_t,x_t),
    \qquad h\in[H].
    \label{eq:prasp_step_pointer}
\end{align}
Here, both $s_{t+1}$ and $\mathbf{p}_{t+1}$ are computed from the state at
iteration $t$. This convention avoids an ambiguity about whether a pointer
transition observes the old or newly updated controller state. A program that
requires the latter behavior can represent it using an additional loop
iteration or by composing the relevant finite transition into $\Psi_h$.

Equivalently, the loop defines a transition
\begin{equation}
    P_{\mathrm{loop}}:
    (M,s_t,\mathbf{p}_t)
    \mapsto
    (M,s_{t+1},\mathbf{p}_{t+1},y_t).
    \label{eq:prasp_loop_transition}
\end{equation}
The input sequence appears unchanged on both sides of this transition.

\subsection{Complete P-RASP Programs}
\label{app:prasp_complete_program}

As defined in Section~\ref{subsec:prasp}, a complete \prasp{} program has the
form
\begin{equation}
    P
    =
    P_{\mathrm{post}}
    \circ
    \bigl(P_{\mathrm{loop}}\bigr)^{T(L)}
    \circ
    P_{\mathrm{pre}}.
    \label{eq:prasp_complete_program}
\end{equation}
The three components have the following roles:

\begin{itemize}
    \item $P_{\mathrm{pre}}$ constructs the fixed input sequence and initializes the
    controller and pointer states.

    \item $P_{\mathrm{loop}}$ repeatedly applies the read, controller-update,
    emission, and pointer-update operations.

    \item $P_{\mathrm{post}}$ maps the final state or the sequence of emitted
    symbols to the required output format.
\end{itemize}

The iteration count $T(L)$ may depend on the input length but the definition of
$P_{\mathrm{loop}}$ and its parameters remain fixed. For example, a sequential
scan may use $T(L)=L$, while an algorithm that performs a fixed number of full
passes may use $T(L)=cL$ for a constant $c$.

The essential difference between \prasp{} and existing RASP-style formalisms is
not merely the repeated application of a fixed program. It is the inclusion of
$\mathbf{p}_t$ in the recurrent state. This enables an input position selected
at iteration $t$ to become the positional reference for iteration $t+1$,
thereby representing an explicit traversal trajectory over the fixed input sequence.

\section{Constructive Expressivity Proofs}
\label{app:expressivity_proofs}

This appendix provides the component constructions underlying
Theorem~\ref{thm:prasp_simulation}. The goal is to establish architectural
expressivity rather than learnability under gradient descent.

\subsection{Assumptions}
\label{app:expressivity_assumptions}

\begin{assumption}[Finite-range sharp selection]
\label{assump:sharp_selection}
Consider a finite set of input positions and a finite displacement range.
Symbolic token and controller predicates admit linearly separable
representations with positive margins. Moreover, query--key scores can be
scaled so that softmax attention approximates any uniquely selected target
position arbitrarily closely.
\end{assumption}

We additionally assume that the RoPE frequencies used for positional selection
distinguish all required displacements in the considered range. This is a
finite-range condition: the results do not imply alias-free addressing at
arbitrarily large positions according to the limitations suggested in \citep{du2026ropedistinguishespositionstokens}.

\subsection{Address Resolution}
\label{app:address_resolution}

\begin{lemma}[Pointer-based address resolution]
\label{lem:pointer_resolution}
Suppose that active pointer $p$ is aligned with one physical input position
$r_{j^*}$. Under Assumption~\ref{assump:sharp_selection}, there exist query and
key projections such that a pointer head attends arbitrarily closely to the
unique position satisfying
\begin{equation}
    r_{j^*}=p
\end{equation}
and retrieves its associated value.
\end{lemma}

\begin{proof}
For each input position $j$, let
\begin{equation}
    \delta_j = r_j-p
\end{equation}
denote its displacement from the active pointer. Consider one two-dimensional
RoPE block with frequency $\theta$:
\begin{equation}
    R_{\delta_j}^{(\theta)}
    =
    \begin{bmatrix}
        \cos(\delta_j\theta) & -\sin(\delta_j\theta) \\
        \sin(\delta_j\theta) &  \cos(\delta_j\theta)
    \end{bmatrix}.
\end{equation}
Choose the projected query and key in this block as
\begin{equation}
\begin{aligned}
    q^{(\theta)}=k^{(\theta)}
    &=
    \begin{bmatrix}
        \sqrt{c}\\
        0
    \end{bmatrix},
    \\ & c>0.
\end{aligned}
\end{equation}
The resulting positional score is
\begin{align}
    \bigl(q^{(\theta)}\bigr)^\top
    R_{\delta_j}^{(\theta)}
    k^{(\theta)}
    \nonumber\\
    &=
    \bigl[\begin{smallmatrix}
        \sqrt{c} & 0
    \end{smallmatrix}\bigr]\!
    \bigl[\begin{smallmatrix}
        \cos(\delta_j\theta) & -\sin(\delta_j\theta)\\
        \sin(\delta_j\theta) &  \cos(\delta_j\theta)
    \end{smallmatrix}\bigr]\!
    \bigl[\begin{smallmatrix}
        \sqrt{c}\\
        0
    \end{smallmatrix}\bigr]
    \nonumber\\
    &=c\cos(\delta_j\theta).
\end{align}
In particular, when $r_j=p$, we have $\delta_j=0$ and the score equals $c$,
its maximum possible value.

Using $D$ RoPE blocks with frequencies
$\theta_1,\ldots,\theta_D$ and choosing
$q^{(m)}=k^{(m)}=(\sqrt{c_m},0)^\top$ in block $m$ gives
\begin{equation}
\begin{aligned}
    K(\delta_j)
    &=
    q^\top R_{\delta_j}k
    \\ & =
    \sum_{m=1}^{D}c_m\cos(\delta_j\theta_m),
    \qquad c_m>0.
\end{aligned}
\end{equation}
At the addressed position $j^*$, where $\delta_{j^*}=0$,
\begin{equation}
    K(0)=\sum_{m=1}^{D}c_m.
\end{equation}
For every nonzero displacement in the considered finite range,
the finite-range RoPE distinguishability assumption ensures that the features do
not alias with those at zero. Hence at least one cosine term is strictly less
than one, while none exceeds one, so
\begin{equation}
\begin{aligned}
    K(0)>K(\delta_j),
    \qquad j\neq j^*.
\end{aligned}
\end{equation}
Because the set of admissible displacements is finite, there exists a uniform
margin $\gamma>0$ such that
\begin{equation}
    s_{j^*}-s_j\geq\gamma,
    \qquad j\neq j^*.
\end{equation}
After scaling the logits by $\beta>0$, the attention probability assigned to
$j^*$ satisfies
\begin{equation}
    a_{j^*}
    =
    \frac{e^{\beta s_{j^*}}}
         {\sum_{j=1}^{L}e^{\beta s_j}}
    \geq
    \frac{1}{1+(L-1)e^{-\beta\gamma}}
    \xrightarrow[\beta\to\infty]{}1.
\end{equation}
Finally, choosing the value projection to preserve the required input value
makes the attention output converge to the value stored at $j^*$. Therefore,
the pointer head implements pointer-based address resolution to arbitrary
accuracy.
\end{proof}

\begin{lemma}[Controller-conditioned relative shift]
\label{lem:pointer_shift}
Let $\mathcal{D}\subset\mathbb{R}$ be a finite set of offsets, and let
$\Delta:\mathcal{S}\rightarrow\mathcal{D}$ map each finite controller state
$s_t\in\mathcal{S}$ to an offset. Suppose that the current pointer $p_t$ is
aligned with a physical input position and that the target address
\begin{equation}
    p_t+\Delta(s_t)
\end{equation}
coincides with a valid input position that is uniquely distinguishable within
the considered RoPE range. Then a pointer head can implement
\begin{equation}
    p_{t+1}=p_t+\Delta(s_t)
\end{equation}
to arbitrary accuracy.
\end{lemma}

Although \prasp{} restricts pointer offsets to integers because its input sequence is
indexed by discrete positions, PoFormer's RoPE-based addressing mechanism is
well-defined for real-valued pointer positions and offsets. The
$\prasp{}$ shift primitive is therefore recovered as the special case
$\mathcal{D}\subset\mathbb{Z}$.

\begin{proof}
Let
\begin{equation}
    \delta_j=r_j-p_t
\end{equation}
be the displacement of input position $j$ from the current pointer. Consider
one two-dimensional RoPE block with frequency $\theta$:
\begin{equation}
    R_{\delta_j}^{(\theta)}
    =
    \begin{bmatrix}
        \cos(\delta_j\theta) & -\sin(\delta_j\theta)\\
        \sin(\delta_j\theta) &  \cos(\delta_j\theta)
    \end{bmatrix}.
\end{equation}
For the controller state $s_t$, write
\begin{equation}
    \Delta_t:=\Delta(s_t).
\end{equation}
Choose the key vector and the controller-conditioned query vector as
\begin{equation}
\begin{aligned}
    k^{(\theta)}
    &=
    \begin{bmatrix}
        \sqrt{c}\\
        0
    \end{bmatrix},
    \\ &
    q^{(\theta)}(s_t)
    =
    R_{\Delta_t}^{(\theta)}k^{(\theta)}
    =
    \begin{bmatrix}
        \sqrt{c}\cos(\Delta_t\theta)\\
        \sqrt{c}\sin(\Delta_t\theta)
    \end{bmatrix},
    \\ & c>0.
\end{aligned}
\end{equation}
The pointer-relative attention score at position $j$ is therefore
\begin{align}
    \bigl(q^{(\theta)}(s_t)\bigr)^\top
    R_{\delta_j}^{(\theta)}
    k^{(\theta)}
    \nonumber\\
    &=
    \bigl[\begin{smallmatrix}
        \sqrt{c}\cos(\Delta_t\theta) &
        \sqrt{c}\sin(\Delta_t\theta)
    \end{smallmatrix}\bigr]
    \nonumber\\
    &\quad \cdot\bigl[\begin{smallmatrix}
        \cos(\delta_j\theta) & -\sin(\delta_j\theta)\\
        \sin(\delta_j\theta) &  \cos(\delta_j\theta)
    \end{smallmatrix}\bigr]
    \bigl[\begin{smallmatrix}
        \sqrt{c}\\
        0
    \end{smallmatrix}\bigr]
    \nonumber\\
    &=
    c
        \cos(\Delta_t\theta)\cos(\delta_j\theta)
        \nonumber\\ &\quad + c\sin(\Delta_t\theta)\sin(\delta_j\theta)
    \nonumber\\
    &=
    c\cos\bigl((\delta_j-\Delta_t)\theta\bigr).
    \label{eq:single_frequency_shift_score}
\end{align}
Hence this score is maximized when
\begin{equation}
    \delta_j=\Delta_t,
\end{equation}
or equivalently,
\begin{equation}
    r_j=p_t+\Delta(s_t).
\end{equation}

For $D$ RoPE blocks with frequencies
$\theta_1,\ldots,\theta_D$, choose
\begin{equation}
\begin{aligned}
    k^{(m)}
    &=
    \begin{bmatrix}
        \sqrt{c_m}\\
        0
    \end{bmatrix},
    \\ &
    q^{(m)}(s_t)
    =
    R_{\Delta_t}^{(\theta_m)}k^{(m)},
    \\ & c_m>0.
\end{aligned}
\end{equation}
The resulting score is
\begin{equation}
    K_{\Delta_t}(\delta_j)
    =
    \sum_{m=1}^{D}
    c_m
    \cos\bigl((\delta_j-\Delta_t)\theta_m\bigr).
    \label{eq:multi_frequency_shift_kernel}
\end{equation}
At the target position \(j^*\), where
\(\delta_{j^*}=\Delta_t\), all cosine terms equal one:
\begin{equation}
    K_{\Delta_t}(\Delta_t)
    =
    \sum_{m=1}^{D}c_m.
\end{equation}
By the finite non-aliasing assumption, this is the unique maximum over the
admissible displacement range. Since that range is finite, there exists a
margin $\gamma>0$ such that
\begin{equation}
    s_{j^*}-s_j\geq\gamma,
    \qquad j\neq j^*.
\end{equation}
Scaling the logits by $\beta>0$ gives
\begin{equation}
    a_{j^*}
    \geq
    \frac{1}{1+(L-1)e^{-\beta\gamma}}
    \xrightarrow[\beta\to\infty]{}1.
\end{equation}
If the updated pointer is obtained from the attended physical positions,
\begin{equation}
    p_{t+1}
    =
    \sum_{j=1}^{L}a_jr_j,
\end{equation}
then
\begin{equation}
    p_{t+1}
    \xrightarrow[\beta\to\infty]{}
    r_{j^*}
    =
    p_t+\Delta(s_t).
\end{equation}

Finally, because both $\mathcal{S}$ and $\mathcal{D}$ are finite, the
controller representation can select the corresponding query vector
$q(s_t)$ through a finite-state lookup implemented by the controller
projection. Thus, the pointer head implements the desired
controller-conditioned relative shift to arbitrary accuracy.
\end{proof}

\begin{lemma}[Finite-range content-conditioned jump]
\label{lem:pointer_jump}
Let the controller define an unrotated content score
\begin{equation}
    \bar{s}_j
    =
    q_\phi(s_t)^\top k_\phi(M_j).
\end{equation}
Suppose this score uniquely selects an input position $j^*$ with margin
$\gamma_\phi>0$:
\begin{equation}
    \bar{s}_{j^*}-\bar{s}_j
    \geq
    \gamma_\phi,
    \qquad j\neq j^*.
    \label{eq:unrotated_jump_margin}
\end{equation}
Assume that all relevant pointer-relative displacements satisfy
\begin{equation}
    |r_j-p_t|\leq D.
\end{equation}
Define
\begin{equation}
    C_\phi
    =
    \lVert q_\phi(s_t)\rVert_2
    \max_j\lVert k_\phi(M_j)\rVert_2
\end{equation}
and
\begin{equation}
    \epsilon_\phi(D)
    =
    \sup_{|\delta|\leq D}
    \lVert R_\delta^\phi-I\rVert_2,
\end{equation}
where $R_\delta^\phi$ denotes the RoPE operator restricted to the subspace used
by the content predicate. If
\begin{equation}
    2C_\phi\epsilon_\phi(D)<\gamma_\phi,
    \label{eq:jump_margin_condition}
\end{equation}
then the pointer-relative attention score preserves $j^*$ as its unique
maximizer. Consequently, a pointer head can implement the content-conditioned
jump
\begin{equation}
    p_{t+1}=r_{j^*}
\end{equation}
to arbitrary accuracy.
\end{lemma}

\begin{proof}
Let
\begin{equation}
    \delta_j=r_j-p_t
\end{equation}
be the displacement of input position $j$ from the current pointer. The
pointer-relative score used by PoFormer is
\begin{equation}
    s_j^\phi
    =
    q_\phi(s_t)^\top
    R_{\delta_j}^\phi
    k_\phi(M_j),
\end{equation}
whereas the desired content-only score is
\begin{equation}
    \bar{s}_j
    =
    q_\phi(s_t)^\top k_\phi(M_j).
\end{equation}

To quantify the effect of the positional rotation, consider one
two-dimensional RoPE block with frequency $\theta$:
\begin{equation}
    R_{\delta_j}^{(\theta)}
    =
    \begin{bmatrix}
        \cos(\delta_j\theta) & -\sin(\delta_j\theta)\\
        \sin(\delta_j\theta) &  \cos(\delta_j\theta)
    \end{bmatrix}.
\end{equation}
The difference between the rotated and unrotated operators is
\begin{equation}
    R_{\delta_j}^{(\theta)}-I
    =
    \begin{bmatrix}
        \cos(\delta_j\theta)-1 & -\sin(\delta_j\theta)\\
        \sin(\delta_j\theta)   & \cos(\delta_j\theta)-1
    \end{bmatrix},
\end{equation}
whose spectral norm is
\begin{equation}
    \left\lVert
        R_{\delta_j}^{(\theta)}-I
    \right\rVert_2
    =
    2\left|
        \sin\left(\frac{\delta_j\theta}{2}\right)
    \right|.
    \label{eq:rope_rotation_distortion}
\end{equation}
Thus, a sufficiently low-frequency RoPE block behaves approximately as the
identity over a bounded displacement range.

For the complete predicate subspace, the score perturbation satisfies
\begin{align}
    \left|s_j^\phi-\bar{s}_j\right|
    &=
    \left|
        q_\phi(s_t)^\top
        \left(R_{\delta_j}^\phi-I\right)
        k_\phi(M_j)
    \right|
    \nonumber\\
    &\leq
    \lVert q_\phi(s_t)\rVert_2
    \left\lVert R_{\delta_j}^\phi-I\right\rVert_2
    \lVert k_\phi(M_j)\rVert_2
    \nonumber\\
    &\leq
    C_\phi\epsilon_\phi(D).
    \label{eq:jump_score_perturbation}
\end{align}
Therefore, for every $j\neq j^*$,
\begin{align}
    s_{j^*}^\phi-s_j^\phi
    &=
    \left(\bar{s}_{j^*}-\bar{s}_j\right)
    +
    \left(s_{j^*}^\phi-\bar{s}_{j^*}\right)
    \nonumber\\
    &\quad -
    \left(s_j^\phi-\bar{s}_j\right)
    \nonumber\\
    &\geq
    \gamma_\phi
    -
    \left|s_{j^*}^\phi-\bar{s}_{j^*}\right|
    -
    \left|s_j^\phi-\bar{s}_j\right|
    \nonumber\\
    &\geq
    \gamma_\phi-2C_\phi\epsilon_\phi(D).
\end{align}
By Condition~\ref{eq:jump_margin_condition}, the remaining margin
\begin{equation}
    \widetilde{\gamma}_\phi
    :=
    \gamma_\phi-2C_\phi\epsilon_\phi(D)
\end{equation}
is strictly positive. Hence $j^*$ remains the unique maximizer of the rotated
attention score.

After scaling the logits by $\beta>0$, the attention probability assigned to
$j^*$ satisfies
\begin{equation}
    a_{j^*}
    \geq
    \frac{1}
    {1+(L-1)e^{-\beta\widetilde{\gamma}_\phi}}
    \xrightarrow[\beta\to\infty]{}1.
\end{equation}
Under the expected-position pointer update,
\begin{equation}
    p_{t+1}
    =
    \sum_{j=1}^{L}a_jr_j,
\end{equation}
we consequently obtain
\begin{equation}
    p_{t+1}
    \xrightarrow[\beta\to\infty]{}
    r_{j^*}.
\end{equation}
Thus, the pointer head implements the desired content-conditioned jump to
arbitrary accuracy.
\end{proof}

\paragraph{Finite validity range}
Suppose the predicate representation is supported on RoPE blocks indexed by
$\mathcal{I}_\phi$, with frequencies $\{\theta_m\}_{m\in\mathcal{I}_\phi}$,
and define
\begin{equation}
    \Theta_\phi
    =
    \max_{m\in\mathcal{I}_\phi}|\theta_m|.
\end{equation}
Because $R_\delta^\phi$ is block diagonal,
\begin{equation}
    \left\lVert R_\delta^\phi-I\right\rVert_2
    =
    \max_{m\in\mathcal{I}_\phi}
    2\left|
        \sin\left(\frac{\delta\theta_m}{2}\right)
    \right|.
\end{equation}
When $D\Theta_\phi\leq\pi$, this gives
\begin{equation}
    \epsilon_\phi(D)
    \leq
    2\sin\left(\frac{D\Theta_\phi}{2}\right).
\end{equation}
A sufficient condition for preserving the content-selected position is
therefore
\begin{equation}
    4C_\phi
    \sin\left(\frac{D\Theta_\phi}{2}\right)
    <
    \gamma_\phi.
    \label{eq:jump_frequency_condition}
\end{equation}
The construction is consequently guaranteed only over a bounded displacement
range. Using lower-frequency RoPE blocks enlarges this range, but no fixed
periodic positional representation guarantees an arbitrarily large
non-distorting range.

\subsection{Finite-State Controller Updates}
\label{app:controller_updates}

\begin{lemma}[Finite-state controller update]
\label{lem:controller_update}
Let $\mathcal{S}$ and $\mathcal{X}$ be finite controller-state and readout
spaces, with injective encodings
\begin{equation}
    e_{\mathcal{S}}:\mathcal{S}\rightarrow\mathbb{R}^{d_s},
    \qquad
    e_{\mathcal{X}}:\mathcal{X}\rightarrow\mathbb{R}^{d_x}.
\end{equation}
Suppose that the controller state and input readout are represented in
separable subspaces, so that the feed-forward module receives
\begin{equation}
    u(s,x)
    =
    e_{\mathcal{S}}(s)\oplus e_{\mathcal{X}}(x).
\end{equation}
If the feed-forward module belongs to an MLP family with the universal
approximation property, then a sufficiently wide MLP can approximate any
finite transition
\begin{equation}
    U:\mathcal{S}\times\mathcal{X}\rightarrow\mathcal{S}
\end{equation}
and any finite output-emission function to arbitrary accuracy.
\end{lemma}

\begin{proof}
Enumerate the finite set $\mathcal{S}\times\mathcal{X}$ as
\begin{equation}
    (s_1,x_1),\ldots,(s_N,x_N),
    \qquad
    N=|\mathcal{S}||\mathcal{X}|,
\end{equation}
and let
\begin{equation}
    u_i
    =
    e_{\mathcal{S}}(s_i)\oplus e_{\mathcal{X}}(x_i),
    \qquad
    v_i
    =
    e_{\mathcal{S}}\bigl(U(s_i,x_i)\bigr).
\end{equation}
Because the encodings are injective, the joint representations
$u_1,\ldots,u_N$ are pairwise distinct.

For each $i$, define the polynomial
\begin{equation}
    \psi_i(u)
    =
    \prod_{\substack{j=1\\j\neq i}}^{N}
    \frac{\lVert u-u_j\rVert_2^2}
         {\lVert u_i-u_j\rVert_2^2}.
    \label{eq:finite_state_basis}
\end{equation}
These functions satisfy
\begin{equation}
    \psi_i(u_j)
    =
    \begin{cases}
        1, & i=j,\\
        0, & i\neq j.
    \end{cases}
\end{equation}
Consequently, the continuous function
\begin{equation}
    F(u)
    =
    \sum_{i=1}^{N}v_i\psi_i(u)
    \label{eq:finite_state_interpolant}
\end{equation}
interpolates the desired transition exactly on the finite set of valid
representations:
\begin{equation}
    F(u_i)
    =
    v_i
    =
    e_{\mathcal{S}}\bigl(U(s_i,x_i)\bigr).
\end{equation}

Let $\mathcal{K}$ be a compact neighborhood containing all valid joint
representations. By the universal approximation property, for every
$\epsilon>0$, there exists a sufficiently wide MLP
$F_\theta$ such that
\begin{equation}
    \sup_{u\in\mathcal{K}}
    \lVert F_\theta(u)-F(u)\rVert_2
    <
    \epsilon.
\end{equation}
In particular,
\begin{equation}
    \left\lVert
        F_\theta(u_i)
        -
        e_{\mathcal{S}}\bigl(U(s_i,x_i)\bigr)
    \right\rVert_2
    <
    \epsilon
\end{equation}
for every valid state--readout pair.

For a residual Transformer block, define the desired correction at $u_i$ as
\begin{equation}
    d_i
    =
    e_{\mathcal{S}}\bigl(U(s_i,x_i)\bigr)
    -
    e_{\mathcal{S}}(s_i).
\end{equation}
Applying the same interpolation argument to the finite mapping
$u_i\mapsto d_i$ yields an MLP whose residual update satisfies
\begin{equation}
    e_{\mathcal{S}}(s_i)+\operatorname{MLP}_\theta(u_i)
    \approx
    e_{\mathcal{S}}\bigl(U(s_i,x_i)\bigr)
\end{equation}
to arbitrary accuracy.

Since $\mathcal{S}$ is finite and its encodings are distinct, their minimum
separation
\begin{equation}
    \rho_{\mathcal{S}}
    =
    \min_{\substack{s,s'\in\mathcal{S}\\s\neq s'}}
    \left\lVert
        e_{\mathcal{S}}(s)-e_{\mathcal{S}}(s')
    \right\rVert_2
\end{equation}
is strictly positive. Choosing
$\epsilon<\rho_{\mathcal{S}}/2$ ensures that the approximate next-state
representation remains closer to the correct state encoding than to any
other state encoding.

The same construction applies to a finite emission function by replacing
$v_i$ with a target logit vector whose unique maximum corresponds to the
required output symbol. Scaling the target logits makes the resulting softmax
probability arbitrarily close to one.
\end{proof}

\subsection{Proof of the Simulation Theorem}
\label{app:simulation_proof}

\begin{proof}[Proof of Theorem~\ref{thm:prasp_simulation}]
The preprocessing stage constructs the fixed input sequence using standard C-RASP \citep{yang2024counting}
operations. Lemma~\ref{lem:pointer_resolution} realizes address resolution and
content readout. Lemma~\ref{lem:pointer_shift} realizes local forward,
backward, stay, and controller-conditioned transitions.
Lemma~\ref{lem:pointer_jump} realizes unique content-conditioned jumps within
the valid displacement range. Lemma~\ref{lem:controller_update} realizes
finite-state controller transitions and output emissions.

Because a \prasp{} program contains only a finite composition of these
operations, PoFormer can allocate attention heads or representational
subspaces to the required reads, shifts, jumps, and controller updates.
Sufficient layer depth composes these operations within one recurrent step,
while recurrent parameter sharing applies the same transition across
iterations. For any fixed finite execution range and prescribed
\(\varepsilon>0\), the attention logits can be scaled by a sufficiently large
fixed inverse temperature so that each softmax selection approximates its
corresponding hard selection within the required accuracy. Composing the
resulting approximations therefore yields a PoFormer that approximates the
controller states, pointer trajectories, and output emissions of the
\prasp{} program to the accuracy stated in
Theorem~\ref{thm:prasp_simulation}.
\end{proof}

\section{P-RASP Programs for Algorithmic Tasks}
\label{app:prasp_task_programs}

We give explicit \prasp{} programs for the tasks in
Corollary~\ref{cor:poformer_tasks}. Each program uses a constant number of
controller states and pointers, and its recurrent transition does not depend
on the input length.
The task descriptions below use zero-based token addresses; a uniform
shift recovers the address convention in Appendix~\ref{app:prasp_state}.

\subsection{Duplicate-Token Copy}
\label{app:prasp_repeated_copy}

Consider an input sequence of the form
\[
    M=(\bos,x_1,\ldots,x_n,\sep),
\]
together with a final token \bottok whose intermediate content state
implements the controller. The target output is
$(x_1,\ldots,x_n,\eos)$.

\begin{proposition}[Duplicate-Token Copy]
\label{prop:prasp_repeated_copy}
There exists a \prasp{} program that solves Duplicate-Token Copy in
$n+1=O(L)$ recurrent iterations.
\end{proposition}

\begin{figure}[t]
\noindent
\begin{minipage}[t]{0.48\linewidth}
\raggedright
\begin{lstlisting}
def update(s, x):
    if x == SEP:
        # Enter the termination state.
        return EOS
    else:
        # Store the currently read symbol.
        return x
\end{lstlisting}
\end{minipage}\hfill
\begin{minipage}[t]{0.48\linewidth}
\raggedright
\begin{lstlisting}
def _layer0(M, s, p):
    if s == BOT:
        # Initialize at the left boundary.
        p0 = p_jump(M, query=BOS)
    else:
        # Advance by a constant offset.
        p0 = p_shift(p, +1)

    x0 = read(M, p0)
    s0 = update(s, x0)
    return s0, p0
\end{lstlisting}
\end{minipage}

\vspace{1em}

\noindent
\begin{minipage}[t]{0.48\linewidth}
\raggedright
\begin{lstlisting}
def _layer1(M, s, p):
    if s == BOS:
        # Move to the first content token.
        p1 = p_shift(p, +1)
    else:
        # Keep the address from layer 0.
        p1 = p_shift(p, 0)

    x1 = read(M, p1)
    s1 = update(s, x1)
    emit(s1)

    if s1 == EOS:
        halt()

    return s1, p1
\end{lstlisting}
\end{minipage}\hfill
\begin{minipage}[t]{0.48\linewidth}
\raggedright
\begin{lstlisting}
def duplicate_token_copy(M):
    s = BOT
    p = bot_position(M)

    while s != EOS:
        s, p = _layer0(M, s, p)
        s, p = _layer1(M, s, p)

    return
\end{lstlisting}
\end{minipage}

\caption{
A \prasp{} program for Duplicate-Token Copy. The first layer initializes or advances
the pointer, and the second layer reads and emits the selected input value.
}
\label{lst:raspp_repeated_copy}
\end{figure}

\subsection{Prefix Parity}
\label{app:prasp_prefix_parity}

For $x_1,\ldots,x_n\in\{0,1\}$, define
\[
    q_i=\bigoplus_{j=1}^{i}x_j.
\]
The target output is $(q_1,\ldots,q_n,\eos)$.

\begin{proposition}[Prefix Parity]
\label{prop:prasp_prefix_parity}
There exists a \prasp{} program that solves Prefix Parity in
$n+1=O(L)$ recurrent iterations.
\end{proposition}

\begin{figure}[t]
\noindent
\begin{minipage}[t]{0.48\linewidth}
\raggedright
\begin{lstlisting}
def update(s, x):
    if s == BOT:
        # Enter the initialization phase.
        return BOS

    if s == BOS:
        # Initialize parity with x_1.
        return x

    if x == SEP:
        # Enter the termination state.
        return EOS

    # Accumulate the running parity.
    return xor(s, x)
\end{lstlisting}
\end{minipage}\hfill
\begin{minipage}[t]{0.48\linewidth}
\raggedright
\begin{lstlisting}
def _layer0(M, s, p):
    if s == BOT:
        # Initialize at the left boundary.
        p0 = p_jump(M, query=BOS)
        x0 = read(M, p0)
        s0 = update(s, x0)
    else:
        # Advance to the next input entry.
        s0 = s
        p0 = p_shift(p, +1)

    return s0, p0
\end{lstlisting}
\end{minipage}

\vspace{1em}

\noindent
\begin{minipage}[t]{0.48\linewidth}
\raggedright
\begin{lstlisting}
def _layer1(M, s, p):
    if s == BOS:
        # Move to the first input bit.
        p1 = p_shift(p, +1)
    else:
        # Keep the address from layer 0.
        p1 = p_shift(p, 0)

    x1 = read(M, p1)
    s1 = update(s, x1)
    emit(s1)

    if s1 == EOS:
        halt()

    return s1, p1
\end{lstlisting}
\end{minipage}\hfill
\begin{minipage}[t]{0.48\linewidth}
\raggedright
\begin{lstlisting}
def prefix_parity(M):
    s = BOT
    p = bot_position(M)

    while s != EOS:
        s, p = _layer0(M, s, p)
        s, p = _layer1(M, s, p)

    return
\end{lstlisting}
\end{minipage}

\caption{
A \prasp{} program for Prefix Parity. The pointer performs a sequential scan,
while the finite controller maintains the running parity.
}
\label{lst:raspp_prefix_parity}
\end{figure}

\subsection{Shuffled Linked-List Traversal}
\label{app:prasp_linked_list}

The input contains a shuffled collection of records of the form
\[
    k_i \;\rightarrow\; v_i,
\]
where every key $k_i$ is unique and $v_i$ is the key of its logical successor.
The distinguished record
$\texttt{<begin>}\rightarrow k_{\mathrm{start}}$ identifies the first node,
and the final node points to \texttt{<end>}. A schematic input sequence is
shown below:

\begin{center}
\begin{adjustbox}{max width=\linewidth}
\setlength{\tabcolsep}{3pt}
\renewcommand{\arraystretch}{1}
\small
\ttfamily
\begin{NiceTabular}{*{15}{c}}[hvlines]
<bos> & <begin> & $\rightarrow$ & $x_1$ & ;
& $x_2$ & $\rightarrow$ & $x_3$ & ;
& $\ldots$ & $x_n$ & $\rightarrow$ & <end>
& <sep> & <bot>
\end{NiceTabular}
\end{adjustbox}
\end{center}

In the flattened input representation used below, the value of each record is
stored at a fixed offset of $+2$ from its key.

\begin{proposition}[Shuffled Linked-List Traversal]
\label{prop:prasp_linked_list}
There exists a \prasp{} program that traverses a shuffled linked list containing
$n$ nodes in $n+1=O(L)$ recurrent iterations.
\end{proposition}

\begin{figure}[t]
\noindent
\begin{minipage}[t]{0.48\linewidth}
\raggedright
\begin{lstlisting}
def update(s, x):
    if x == BEGIN:
        # Enter the traversal phase.
        return BEGIN

    if x == END:
        # Enter the termination state.
        return EOS

    # Store the successor key.
    return x
\end{lstlisting}
\end{minipage}\hfill
\begin{minipage}[t]{0.48\linewidth}
\raggedright
\begin{lstlisting}
def _layer0(M, s, p):
    if s == BOT:
        # Find the distinguished start key.
        p0 = p_jump(M, query=BEGIN)
    else:
        # Preserve the current address.
        p0 = p_shift(p, 0)

    x0 = read(M, p0)
    s0 = update(s, x0)
    return s0, p0
\end{lstlisting}
\end{minipage}

\vspace{1em}

\noindent
\begin{minipage}[t]{0.48\linewidth}
\raggedright
\begin{lstlisting}
def _layer1(M, s, p):
    if s == BEGIN:
        # Preserve the initialization address.
        p1 = p_shift(p, 0)
    else:
        # Select the record whose key is s.
        p1 = p_jump(
            M,
            query=s,
            predicate=is_key
        )

    x1 = read(M, p1)
    s1 = update(s, x1)
    return s1, p1
\end{lstlisting}
\end{minipage}\hfill
\begin{minipage}[t]{0.48\linewidth}
\raggedright
\begin{lstlisting}
def _layer2(M, s, p):
    # Move from a key to its value field.
    p2 = p_shift(p, +2)

    # Read the logical successor key.
    x2 = read(M, p2)
    s2 = update(s, x2)
    emit(s2)

    if s2 == EOS:
        halt()

    return s2, p2
\end{lstlisting}
\end{minipage}

\vspace{1em}

\noindent
\begin{minipage}[t]{0.48\linewidth}
\raggedright
\begin{lstlisting}
def shuffled_linked_list(M):
    s = BOT
    p = bot_position(M)

    while s != EOS:
        s, p = _layer0(M, s, p)
        s, p = _layer1(M, s, p)
        s, p = _layer2(M, s, p)

    return
\end{lstlisting}
\end{minipage}

\caption{
A \prasp{} program for Shuffled Linked-List Traversal. Each iteration jumps to
the record matching the current key and then shifts to its successor field.
}
\label{lst:raspp_shuffled_linked_list}
\end{figure}

\section{Experimental Details}
\label{app:experimental_details}

\subsection{Task Definition and Configuration}
\label{app:task_configurations}

We provide the complete definitions and data-generation settings for the six
basic algorithmic tasks. Unless otherwise stated, an input consists of a
fixed input prefix
\[
    M=(\texttt{<bos>},x_1,\ldots,x_n,\texttt{<sep>})
\]
followed by the recurrent controller token \texttt{<bot>}. The controller
token is not included in the target sequence, and every output terminates with
\texttt{<eos>}. Table~\ref{tab:task_data_configurations} summarizes the task-specific
generation settings.

\paragraph{Duplicate-Token Copy}
Duplicate-Token Copy is adapted from the Copy with Repeating Tokens setting
\citep{zhou2024what,huang2025a,fan2025looped} and tests stable left-to-right traversal. Its
input and target are

\begin{center}
\begin{adjustbox}{max width=\linewidth}
\setlength{\tabcolsep}{3pt}
\renewcommand{\arraystretch}{1}
\small
\ttfamily
\begin{NiceTabular}{*{7}{c}}[hvlines]
<bos> & $x_1$ & $x_2$ & $\cdots$ & $x_n$ & <sep> & <bot> \\
\end{NiceTabular}
\qquad
\(\longrightarrow\)
\qquad
\begin{NiceTabular}{*{5}{c}}[hvlines]
$x_1$ & $x_2$ & $\cdots$ & $x_n$ & <eos> \\
\end{NiceTabular}
\end{adjustbox}
\end{center}

Content tokens use the 26 lowercase letters \(\{a,\ldots,z\}\); special
control tokens are reserved for input formatting and decoding. The first
content token is sampled uniformly from the alphabet. For each subsequent
position, with probability \(0.5\) we copy a token from a previously
generated position; otherwise, we draw uniformly from the alphabet.
This repetition rate creates ambiguity for content-based retrieval.
A fresh draw may also match an earlier symbol, so the repetition rate
specifies the probability of copying rather than the realized fraction
of duplicate tokens.

\paragraph{Reverse}
Reverse uses the same input distribution as Duplicate-Token Copy but requires
right-to-left traversal:

\begin{center}
\begin{adjustbox}{max width=\linewidth}
\setlength{\tabcolsep}{3pt}
\renewcommand{\arraystretch}{1}
\small
\ttfamily
\begin{NiceTabular}{*{7}{c}}[hvlines]
<bos> & $x_1$ & $x_2$ & $\cdots$ & $x_n$ & <sep> & <bot> \\
\end{NiceTabular}
\qquad
\(\longrightarrow\)
\qquad
\begin{NiceTabular}{*{5}{c}}[hvlines]
$x_n$ & $x_{n-1}$ & $\cdots$ & $x_1$ & <eos> \\
\end{NiceTabular}
\end{adjustbox}
\end{center}

The input again has repetition rate \(0.5\), so the model must distinguish
different occurrences of the same symbol. In contrast to Duplicate-Token
Copy, the required pointer transition moves backward through memory, testing
whether the architecture can learn traversal against the causal
left-to-right direction. Standard Transformers typically exhibit lower performance on Reverse than on Copy \citep{kazemnejad2023the}.

\paragraph{Prefix Parity}
Prefix Parity combines forward traversal with recurrent finite-state
accumulation. For a binary input sequence, the task is

\begin{center}
\begin{adjustbox}{max width=\linewidth}
\setlength{\tabcolsep}{3pt}
\renewcommand{\arraystretch}{1}
\small
\ttfamily
\begin{NiceTabular}{*{7}{c}}[hvlines]
<bos> & $x_1$ & $x_2$ & $\cdots$ & $x_n$ & <sep> & <bot> \\
\end{NiceTabular}
\qquad
\(\longrightarrow\)
\qquad
\begin{NiceTabular}{*{5}{c}}[hvlines]
$s_1$ & $s_2$ & $\cdots$ & $s_n$ & <eos> \\
\end{NiceTabular}
\end{adjustbox}
\end{center}

Here \(x_i,s_i\in\{0,1\}\), and each target token is the parity of the
corresponding input prefix:
\begin{equation}
    s_i=\bigoplus_{j=1}^{i}x_j.
\end{equation}
The pointer follows the same left-to-right trajectory as in Duplicate-Token
Copy, while the controller maintains and updates a single parity bit.

\paragraph{Flip-Flop}
Flip-Flop tests persistent finite-state updates during sequential traversal.
Each input token is an operation from
\[\begin{aligned}
    \mathcal{X}_{\mathrm{ff}}
    &=
    \bigl\{
        \texttt{<ignore>},
        \texttt{<read>},\\
        &\texttt{<write\_0>},
        \texttt{<write\_1>}
    \bigr\}.
\end{aligned}\]
The input and densely supervised target have the form

\begin{center}
\begin{adjustbox}{max width=\linewidth}
\setlength{\tabcolsep}{3pt}
\renewcommand{\arraystretch}{1}
\small
\ttfamily
\begin{NiceTabular}{*{7}{c}}[hvlines]
<bos> & $x_1$ & $x_2$ & $\cdots$ & $x_n$ & <sep> & <bot> \\
\end{NiceTabular}
\qquad
\(\longrightarrow\)
\qquad
\begin{NiceTabular}{*{5}{c}}[hvlines]
$s_1$ & $s_2$ & $\cdots$ & $s_n$ & <eos> \\
\end{NiceTabular}
\end{adjustbox}
\end{center}

Starting from a fixed initial binary state \(s_0\), the transition is
\begin{equation}
    s_i
    =
    \begin{cases}
        0, & x_i=\texttt{<write\_0>},\\
        1, & x_i=\texttt{<write\_1>},\\
        s_{i-1},
        & x_i\in\{\texttt{<ignore>},\texttt{<read>}\}.
    \end{cases}
\end{equation}
The target symbol at every step represents the resulting state \(s_i\).
Thus, the task separates stable positional traversal from command-conditioned
state overwriting and persistence.

\paragraph{Unique Set}
Unique Set requires the model to identify the first occurrence of each symbol
while preserving the original sequence length and order:

\begin{center}
\begin{adjustbox}{max width=\linewidth}
\setlength{\tabcolsep}{3pt}
\renewcommand{\arraystretch}{1}
\small
\ttfamily
\begin{NiceTabular}{*{7}{c}}[hvlines]
<bos> & $x_1$ & $x_2$ & $\cdots$ & $x_n$ & <sep> & <bot> \\
\end{NiceTabular}
\qquad
\(\longrightarrow\)
\qquad
\begin{NiceTabular}{*{5}{c}}[hvlines]
$y_1$ & $y_2$ & $\cdots$ & $y_n$ & <eos> \\
\end{NiceTabular}
\end{adjustbox}
\end{center}

The output at position \(i\) is
\begin{equation}
    y_i
    =
    \begin{cases}
        x_i, & x_i\notin\{x_1,\ldots,x_{i-1}\},\\
        \texttt{<pad>}, & \text{otherwise}.
    \end{cases}
\end{equation}
For example,
\[\begin{gathered}
\begin{NiceTabular}{*{5}{c}}[hvlines]
$a$ & $b$ & $a$ & $c$ & $b$
\end{NiceTabular}
\end{gathered}\]\[\longrightarrow\]\[\begin{gathered}
\begin{NiceTabular}{*{5}{c}}[hvlines]
$a$ & $b$ & \texttt{<pad>} & $c$ & \texttt{<pad>}
\end{NiceTabular}.
\end{gathered}\]
We use repetition rate \(0.25\). Solving the task requires combining
left-to-right traversal with a content-based test of whether the currently
addressed symbol has appeared earlier.

\paragraph{Shuffled Linked-List Traversal}
Shuffled Linked-List Traversal evaluates content-conditioned, non-local
address transitions. The memory contains records of the form \(u\rightarrow
v\), where every key \(u\) is unique and \(v\) identifies its logical
successor. The records are randomly permuted, so logical neighbors are
generally non-adjacent in physical memory. A schematic example is

\begin{center}
\begin{adjustbox}{max width=\linewidth}
\setlength{\tabcolsep}{2.5pt}
\renewcommand{\arraystretch}{1}
\scriptsize
\ttfamily
\begin{NiceTabular}{*{15}{c}}[hvlines]
<bos> & <begin> & $\rightarrow$ & $i_1$ & ;
& $i_{\pi(1)}$ & $\rightarrow$ & $\operatorname{next}(i_{\pi(1)})$ & ;
& $\cdots$ & $i_{\pi(n)}$ & $\rightarrow$
& $\operatorname{next}(i_{\pi(n)})$ & <sep> & <bot>
\end{NiceTabular}
\end{adjustbox}
\end{center}

Here \(\pi\) is a random permutation of the node records,
\(\operatorname{next}(i_n)=\texttt{<end>}\), and the target is

\begin{center}
\begin{adjustbox}{max width=\linewidth}
\setlength{\tabcolsep}{3pt}
\renewcommand{\arraystretch}{1}
\small
\ttfamily
\begin{NiceTabular}{*{5}{c}}[hvlines]
$i_1$ & $i_2$ & $\cdots$ & $i_n$ & <eos> \\
\end{NiceTabular}
\end{adjustbox}
\end{center}

At each step, the model must read the successor identifier associated with the
current node and jump to the key position of the matching record. Because a
node identifier may occur both as a record key and as another record's value,
selection must depend jointly on token identity and structural role.

\begin{table}[t]
    \centering
    \caption{Data-generation and evaluation configurations for the basic and
    advanced tasks. Vocabulary sizes include task-specific special tokens.}
    \label{tab:task_data_configurations}
    \small
    \setlength{\tabcolsep}{4pt}
    \renewcommand{\arraystretch}{1.05}
    \begin{tabular}{lcccc}
        \toprule
        \textbf{Task}
        & \textbf{Train Length}
        & \textbf{Evaluation Length}
        & \textbf{Vocabulary}
        & \textbf{Repetition Rate} \\
        \midrule
        Duplicate-Token Copy       & 2--60 & 2--200 & 31  & 0.50 \\
        Reverse                    & 2--60 & 2--200 & 31  & 0.50 \\
        Parity              & 2--60 & 2--120 & 7   & --   \\
        Flip-Flop                  & 2--60 & 2--120 & 11  & --   \\
        Unique Set                 & 2--60 & 2--120 & 105 & 0.25 \\
        Shuffled Linked-List       & 2--30 & 2--60  & 265 & --   \\
        \midrule
        Bidirectional Copy         & 2--60 & 2--200 & 33  & 0.25   \\
        Binary Addition            & 1--20 & 2--40  & 8   & --   \\
        \bottomrule
    \end{tabular}
\end{table}

\subsection{Model and Optimization}
\label{app:training_details}

We compare PoFormer against five baseline settings. All models use decoder-only Transformer architectures with
RMSNorm pre-normalization and SwiGLU feed-forward networks.
All models are supervised on the same target tokens. Non-looped baselines
use autoregressive NTP; recurrent models read the output sequence from
the evolving last-token state.

\begin{itemize}

    \item \textbf{NoPE NTP Transformer}
    A standard decoder-only Transformer trained with next-token prediction and
    no explicit positional encoding. This baseline evaluates how far purely
    content-based attention can solve the considered algorithmic tasks without
    an external positional prior.

    \item \textbf{APE NTP Transformer}
    A standard decoder-only Transformer trained with next-token prediction and
    learned absolute positional embeddings. In both training and evaluation, we
    allocate positional embeddings up to the maximum sequence length used in
    the experiments. To strengthen the length-generalization ability of this
    baseline, we additionally apply a random positional-offset strategy
    \citep{huang2025a} during training: each training example is assigned a
    randomly sampled offset before its absolute positions are looked up.

    \item \textbf{RoPE NTP Transformer} \citep{su2024roformer}
    A standard decoder-only Transformer trained with next-token prediction and
    Rotary Positional Embeddings. The RoPE configuration, including the base
    frequency, is matched to the corresponding PoFormer model. This baseline
    evaluates whether improved length generalization can be explained solely
    by the use of rotary position encoding.

    \item \textbf{ALiBi NTP Transformer} \citep{press2022train}
    A standard decoder-only Transformer trained with next-token prediction and
    ALiBi attention biases. This baseline introduces a monotonic
    distance-dependent inductive bias directly into attention logits and
    provides an alternative extrapolatable positional mechanism.

    \item \textbf{Loop-RoPE Transformer}
A weight-sharing Transformer with the same decoder-block design,
controller-only recurrence, and decoding procedure as PoFormer. It uses
standard RoPE attention without pointer states. Backbone configurations
match in the scale-matched setting; the main comparison uses enlarged
baselines on five tasks. This provides a recurrent architecture control
for explicit addressing.
\end{itemize}

\paragraph{Optimization and Evaluation Protocol}

All models use AdamW optimization with weight decay \(0.01\), batch size 64,
and gradient clipping with maximum norm \(1.0\). Unless otherwise specified,
learning rates are constant within each curriculum phase or stage. The learning rate and total number of optimization steps are selected
according to model and task difficulty.

For each sequence length, we generate a training bucket containing 4,096
examples and an evaluation bucket containing 512 examples. Curriculum schedules are described in
Appendix~\ref{app:curriculum_details}. During training, we evaluate models
every 200 optimization steps on fixed validation sets spanning the full
ID training-length range. We record per-length ID accuracy, mean
validation EM, and loss. For all models, the best checkpoint maximizes
mean sequence-level EM across validation sets for all ID training lengths. The training
accuracy used for curriculum advancement is separate from this validation
criterion; OOD test accuracy is used only for evaluation.

APE and RoPE use the same random positional-offset augmentation
during training. RoPE-based models use
\(\theta_{\mathrm{base}}=10^6\) and
\(d_{\mathrm{rot}}=\min(128,d_{\mathrm{head}})\) unless otherwise specified.
ALiBi uses head-specific linear attention biases.

For PoFormer, pointer supervision is \textbf{NOT} provided for any basic task.
The model learns latent pointer dynamics solely through the task objective.
During training, pointer updates use a differentiable expected-position update,
whereas during evaluation PoFormer uses a pointer-attention temperature of
$0.75$ and replaces the expected-position update with an argmax address update.
This difference is intentional: the differentiable update facilitates
gradient-based optimization, while the evaluation-time discrete address update
aligns the learned pointer dynamics with the hard-selection semantics assumed
by P-RASP.

\begin{figure}[t]
    \centering
    \includegraphics[width=0.31\linewidth]{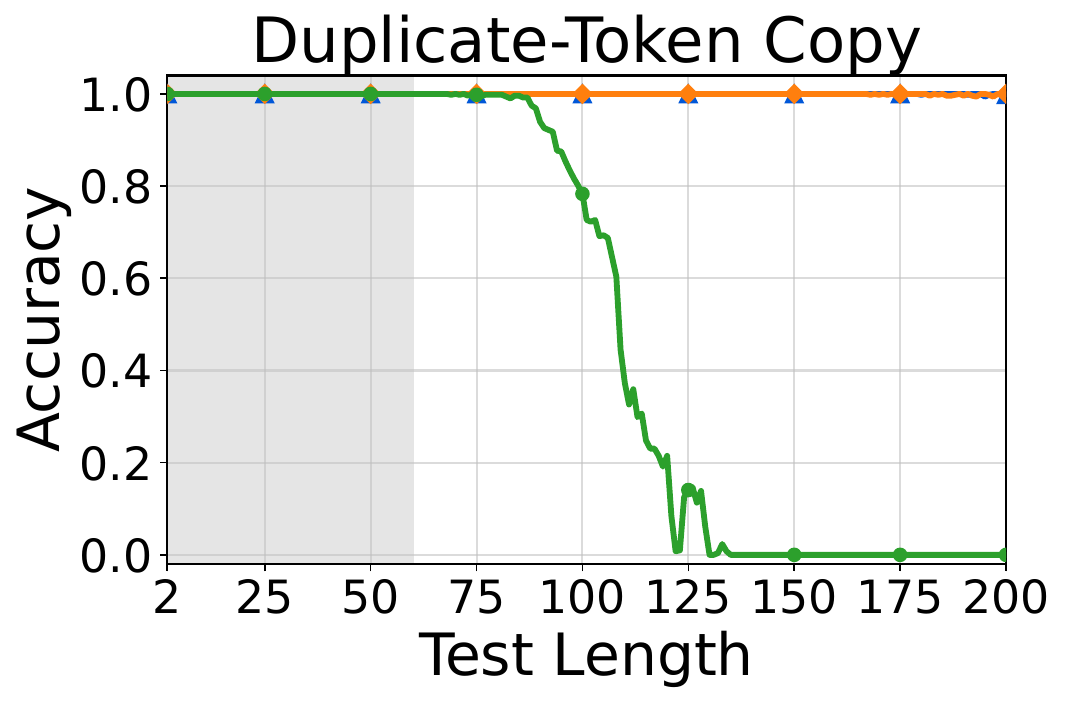}
    \includegraphics[width=0.31\linewidth]{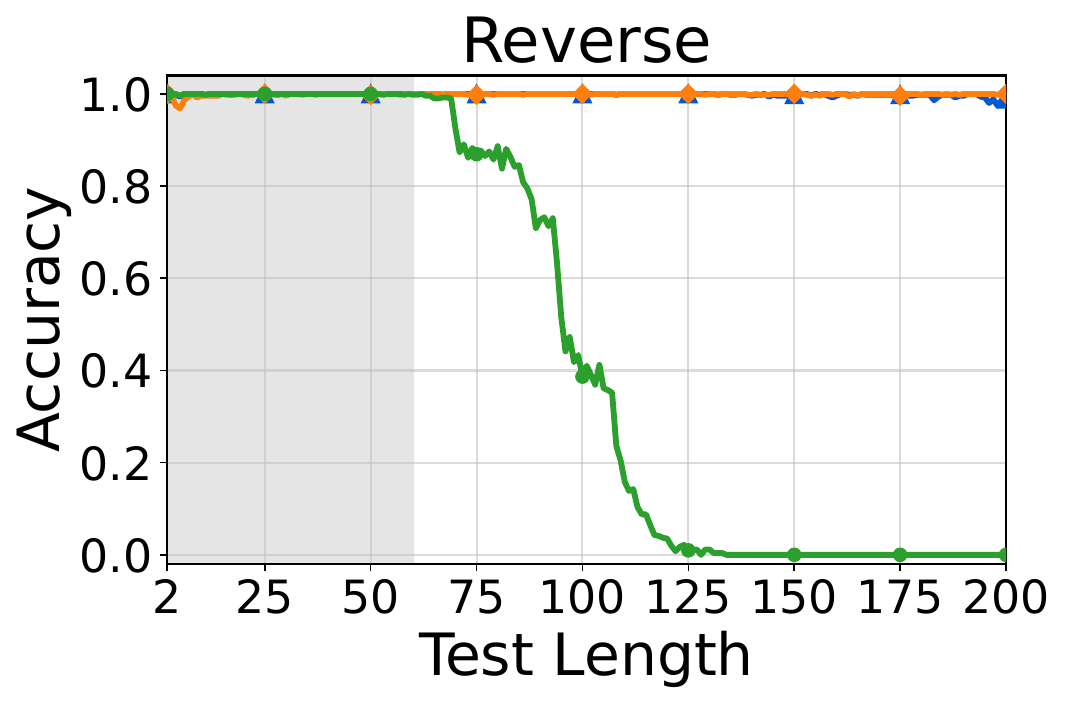}
    \includegraphics[width=0.8\linewidth]{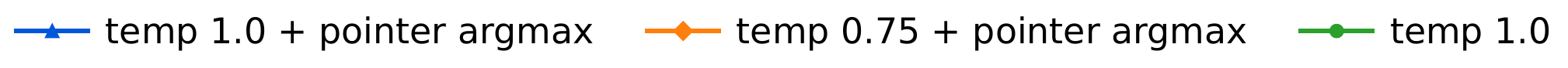}
    \caption{
    Effect of pointer-update discretization on Duplicate-Token Copy and Reverse.
    The shaded region denotes the training-length range.
    In the legend, \texttt{pointer argmax} indicates that the pointer is updated
    to the physical position with the maximum attention weight, while
    \texttt{temp} specifies the softmax temperature used to compute the
    pointer-attention distribution. The train--test-matched expected-position
    configuration (\texttt{temp 1.0}, without \texttt{pointer argmax}) already
    generalizes beyond the training range, while evaluation-time argmax addressing
    substantially extends the reliable extrapolation horizon, consistent with
    discretization preventing the accumulation of fractional pointer errors.
}
\label{fig:train_test_pointer_update}
\end{figure}

To clarify the effect of this train--test difference, we use
Duplicate-Token Copy and Reverse as a representative example and compare the
evaluation-time argmax update with the train--test-matched expected-position
update. As shown in Fig.~\ref{fig:train_test_pointer_update}, the
train--test-matched soft configuration already generalizes beyond the maximum
training length, showing that the learned recurrent pointer dynamics themselves
acquire an extrapolatable relative-address transition. Its accuracy nevertheless
degrades at longer execution horizons, consistent with the accumulation of
fractional pointer errors under repeated soft updates. In contrast,
evaluation-time argmax addressing substantially extends the reliable
extrapolation range by projecting each update onto a discrete physical address.
We therefore view discretization as a robustness mechanism for long-horizon
execution rather than as the source of the learned traversal rule. This
execution regime also more closely matches the discrete address transitions
characterized by P-RASP.

\[\begin{gathered}
\underbrace{
p_{t+1}=\sum_j a_j r_j
}_{\text{Training: differentiable expected-position update}}
\\ \Downarrow \\
\underbrace{
p_{t+1}=r_{j^\star},\quad j^\star=\arg\max_j a_j
}_{\text{Evaluation: discrete hardmax address update}}
\end{gathered}\]

\begin{table}[t]
\caption{PoFormer backbone scale configurations. In the scale-matched
experiments, baseline models use the same backbone scale for each task.}
\label{tab:model_config}
\centering
\small
\setlength{\tabcolsep}{6pt}
\begin{tabular}{lcccccc}
\toprule
Task & Layers & Heads & \(d_{\mathrm{model}}\) & \(d_{\mathrm{ff}}\)
& Pointer Heads & Slave Heads \\
\midrule
Duplicate-Token Copy
& 2 & 2 & 256 & 512
& 1 & 1 \\

Reverse
& 2 & 2 & 256 & 512
& 1 & 1 \\

Prefix Parity
& 2 & 2 & 256 & 512
& 1 & 1 \\

Flip-Flop
& 2 & 2 & 256 & 512
& 1 & 1 \\

Unique Set
& 2 & 2 & 256 & 512
& 1 & 1 \\

Shuffled Linked List
& 3 & 2 & 256 & 512
& 1 & 1 \\

\midrule
Bidirectional Copy
& 2 & 2 & 256 & 512
& 1 & 1 \\

Binary Addition
& 2 & 4 & 512 & 1024
& 2 & 2 \\

\bottomrule
\end{tabular}

\medskip
\caption{Baseline backbone scale configurations for the six basic tasks
in Figure~\ref{fig:basic_task_results}. ``All'' denotes NoPE, APE, RoPE,
ALiBi, and Loop-RoPE. Unique Set uses a larger Loop-RoPE backbone than
its NTP baselines.}
\label{tab:baseline_backbone_config}
\begin{tabular}{llcccc}
\toprule
Task & Baselines & Layers & Heads & \(d_{\mathrm{model}}\) & \(d_{\mathrm{ff}}\) \\
\midrule
Duplicate-Token Copy & All & 4 & 4 & 256 & 512 \\
Reverse & All & 4 & 4 & 256 & 512 \\
Prefix Parity & All & 12 & 12 & 768 & 1536 \\
Flip-Flop & All & 4 & 4 & 256 & 512 \\
Unique Set & NoPE, APE, RoPE, ALiBi & 4 & 4 & 256 & 512 \\
Unique Set & Loop-RoPE & 8 & 8 & 768 & 1536 \\
Shuffled Linked List & All & 3 & 2 & 256 & 512 \\
\bottomrule
\end{tabular}
\end{table}

\subsubsection{Curriculum Schedule}
\label{app:curriculum_details}

Let $L_{\mathrm{train}}$ denote the maximum training length for a task.
Schedules vary by task but follow the protocols below.

\begin{figure}[t]
    \centering
    \includegraphics[width=0.49\textwidth]
        {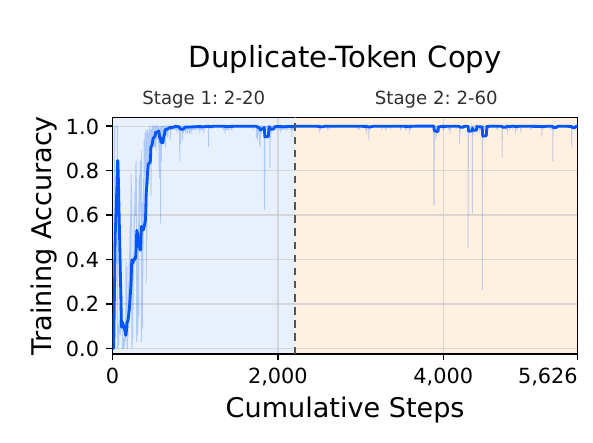}
    \hfill
    \includegraphics[width=0.49\textwidth]
        {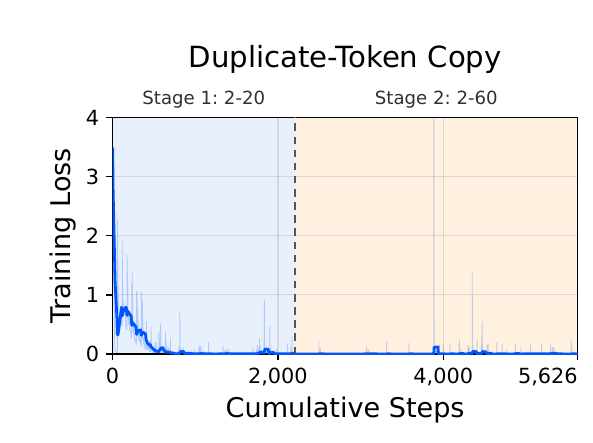}
    \caption{Two-stage training dynamics of PoFormer on Duplicate-Token Copy.
    Left: training accuracy; right: training loss from the same run.
    Shading marks length ranges 2--20 and 2--60; the dashed line marks
    the stage transition after 2,204 steps. Faint curves show raw logs;
    solid curves show trailing 50-step means computed separately within
    each stage. The second stage takes 3,422 additional steps, bringing
    PoFormer to convergence in 5,626 optimization steps, whereas baselines
    on this task typically require more than 100,000 steps to converge
    across the full ID length range. Accuracy remains largely stable
    after the length expansion, consistent with reusing the addressing
    strategy acquired on shorter inputs.}
    \label{fig:copy_two_stage_training}
\end{figure}

\paragraph{PoFormer}
PoFormer uses two phases. It first trains on short inputs with lengths up
to approximately $L_{\mathrm{train}}/3$. After convergence over this
short-length range, the maximum sampled length is increased to
$L_{\mathrm{train}}$, retaining shorter examples during expansion.
Within each phase, training cycles through length buckets from short to
long. The first phase uses a larger task-dependent learning rate,
typically between $3\times10^{-4}$ and $10^{-3}$; the expansion phase
reduces it to between $10^{-5}$ and $10^{-4}$.
Figure~\ref{fig:copy_two_stage_training} illustrates the two phases for
a representative Duplicate-Token Copy run.

\paragraph{Baselines}
Baselines generally use a multi-stage curriculum that increases the maximum
training length in increments of 10, for example $2$--$10$, $2$--$20$,
$2$--$30$, $\ldots$, until the task's maximum training length is reached. Each
stage retains all shorter lengths. The model advances only after
sequence-level training exact-match accuracy at every length in the
current range reaches a preset threshold (e.g., $0.97$).
Each stage permits at most $50{,}000$ optimization steps. If
its threshold is not reached within this budget, the run terminates at
that stage. Otherwise, training continues through successive stages and
ends after the final range meets the threshold. All models use the same
task examples and output-token supervision. Best checkpoints are selected
using mean validation EM over the full ID training-length range, as
described in Appendix~\ref{app:training_details}.

\subsection{Scale-Matched Baseline Comparison}
\label{app:scale_matched_baselines}

\begin{figure}[t]
    \centering
    \includegraphics[width=0.31\linewidth]
        {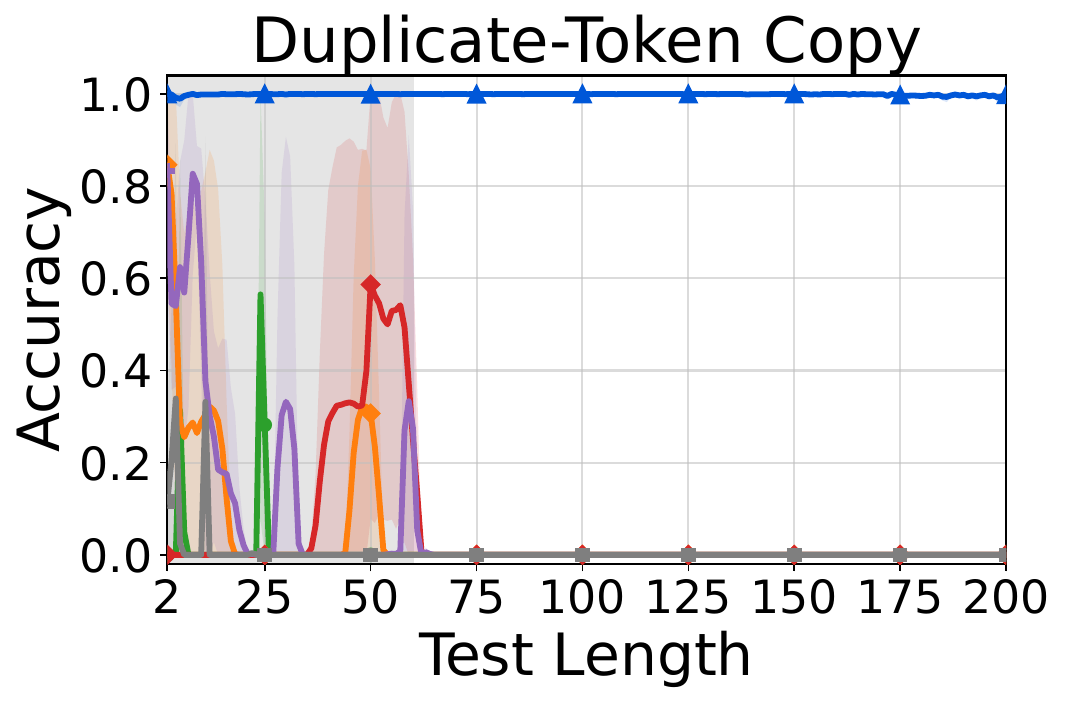}
    \includegraphics[width=0.31\linewidth]
        {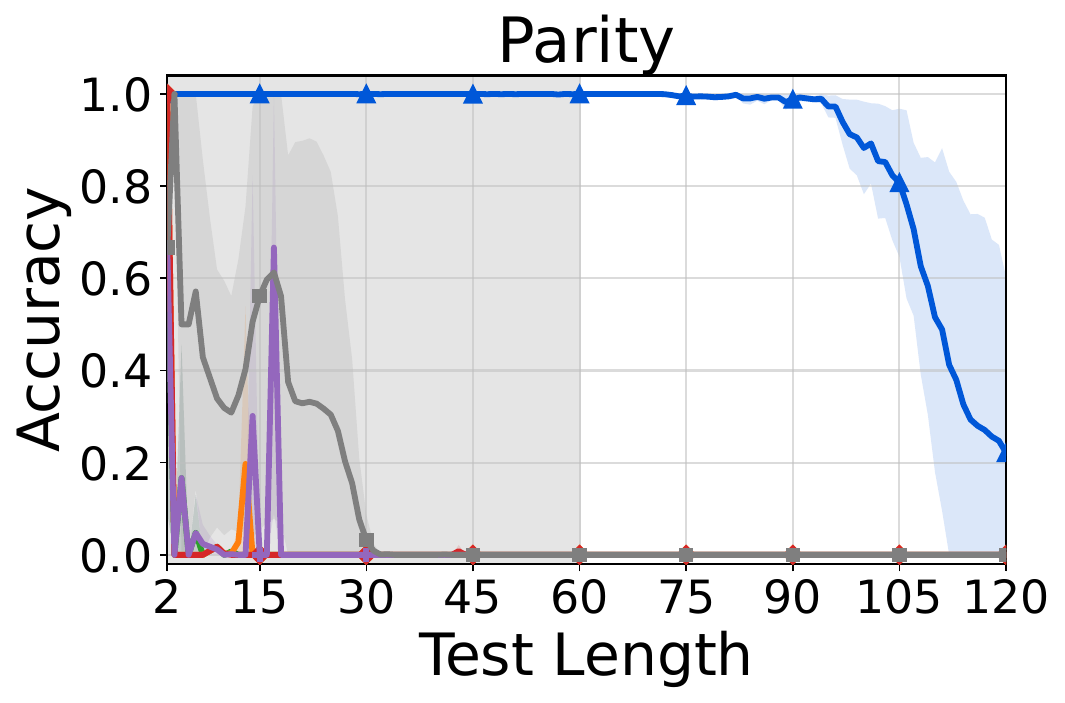}
    \includegraphics[width=0.31\linewidth]
        {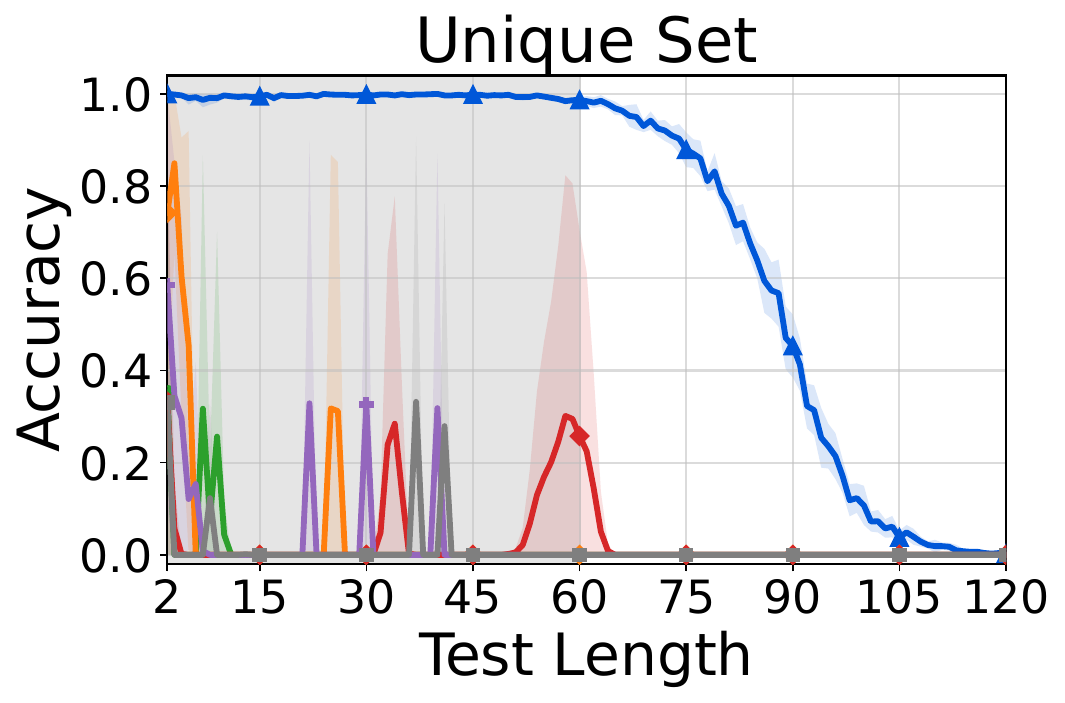}

    \includegraphics[width=0.31\linewidth]
        {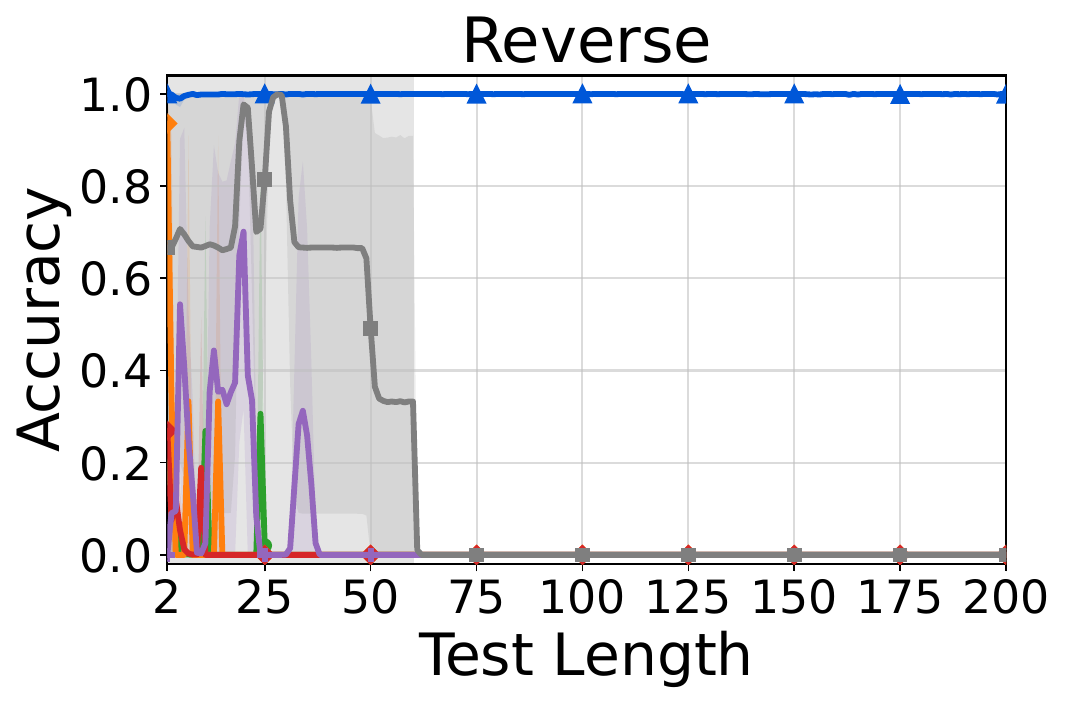}
    \includegraphics[width=0.31\linewidth]
        {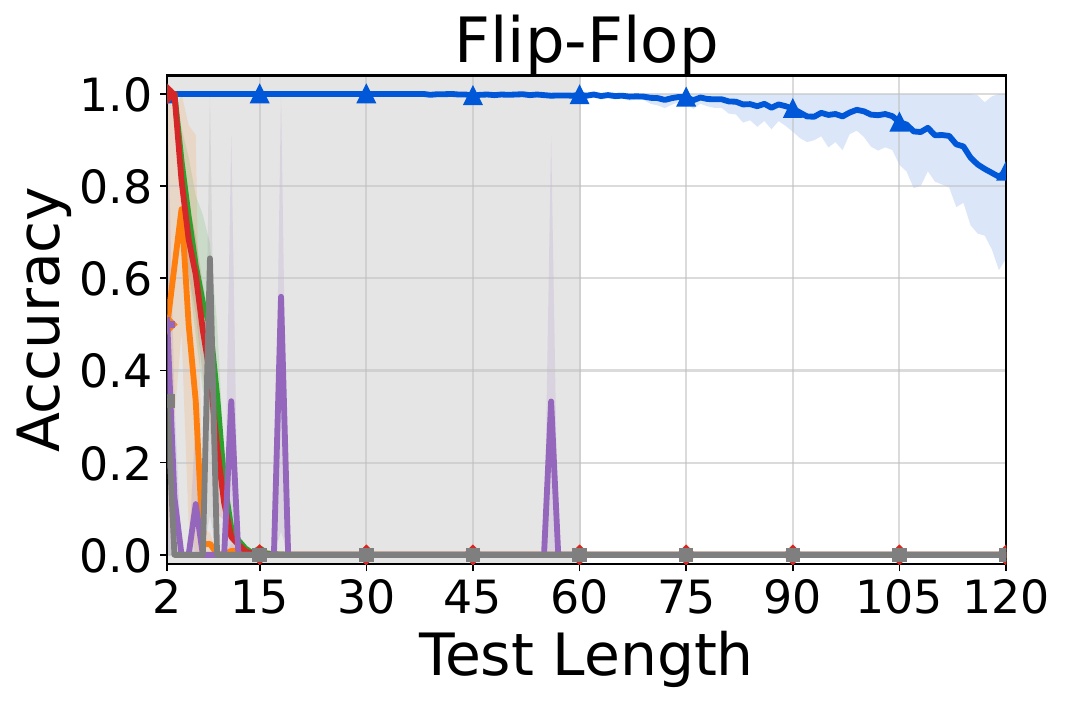}
    \includegraphics[width=0.31\linewidth]
        {figures/id_fitted_accuracy/shuffled_linked_list_id_perfect.pdf}

    \includegraphics[width=0.9\linewidth]
        {figures/accuracy/final_accuracy_legend_horizontal.pdf}
    \caption{Scale-matched comparison of PoFormer and baseline models on six basic tasks. Within each task, all models use the same backbone scale (Table~\ref{tab:model_config}). Curves show mean EM accuracy \(\pm\) SD over three seeds; the background shading marks the training-length range. Several baselines struggle to learn the tasks even within this range.}
    \label{fig:scale_matched_results}
\end{figure}

The main-text comparison in Figure~\ref{fig:basic_task_results} focuses on
length generalization after strong ID fitting. It uses enlarged baseline
backbones where needed (Table~\ref{tab:baseline_backbone_config}) to improve
ID performance before assessing extrapolation beyond the training range.
The scale-matched comparison instead evaluates both learning the task at
training lengths and generalizing to longer inputs under the same backbone
scale.

Figure~\ref{fig:scale_matched_results} compares PoFormer with five baseline
settings on six basic tasks using the per-task configurations in
Table~\ref{tab:model_config}. At matched scale, PoFormer shows substantially
stronger length generalization and better ID learning overall. Several
baselines struggle to learn sensitive tasks even within the training-length
range at this compact scale. The advantage of explicit recurrent addressing
therefore extends to learning effective task procedures with limited model
capacity, as well as executing them on longer inputs.

\subsection{Advanced Tasks and Pointer Supervision}
\label{app:pointer_supervision_details}
\label{subsec:advanced_tasks}

\begin{figure}[t]
    \centering
    \includegraphics[width=0.28\linewidth]
        {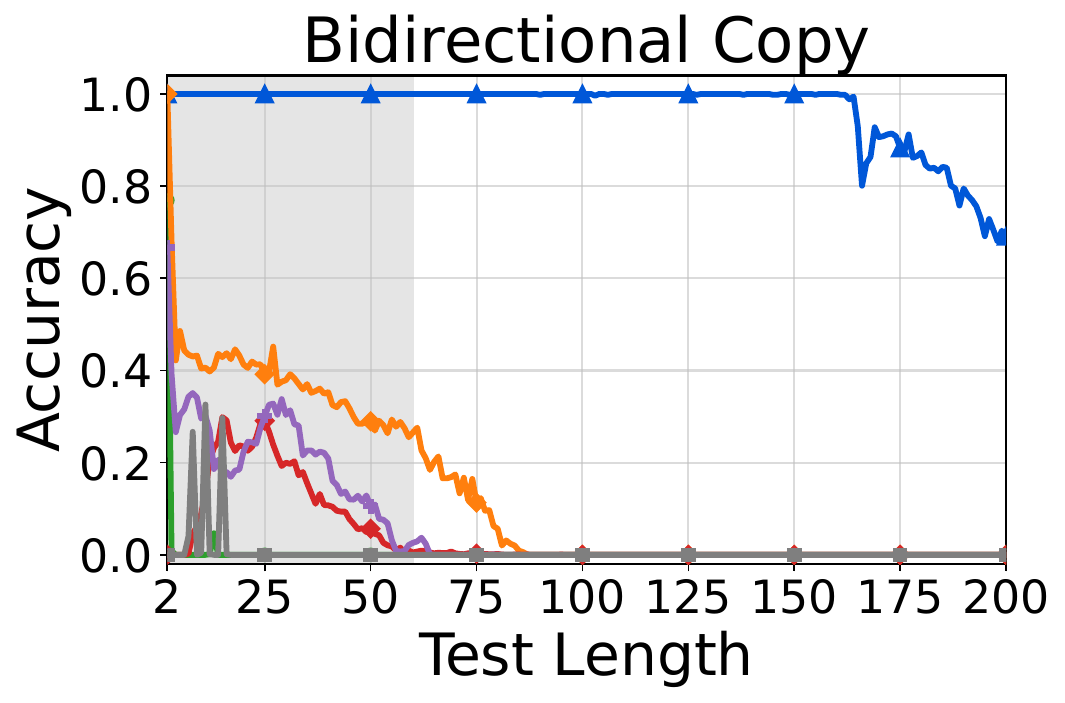}
    \includegraphics[width=0.28\linewidth]
        {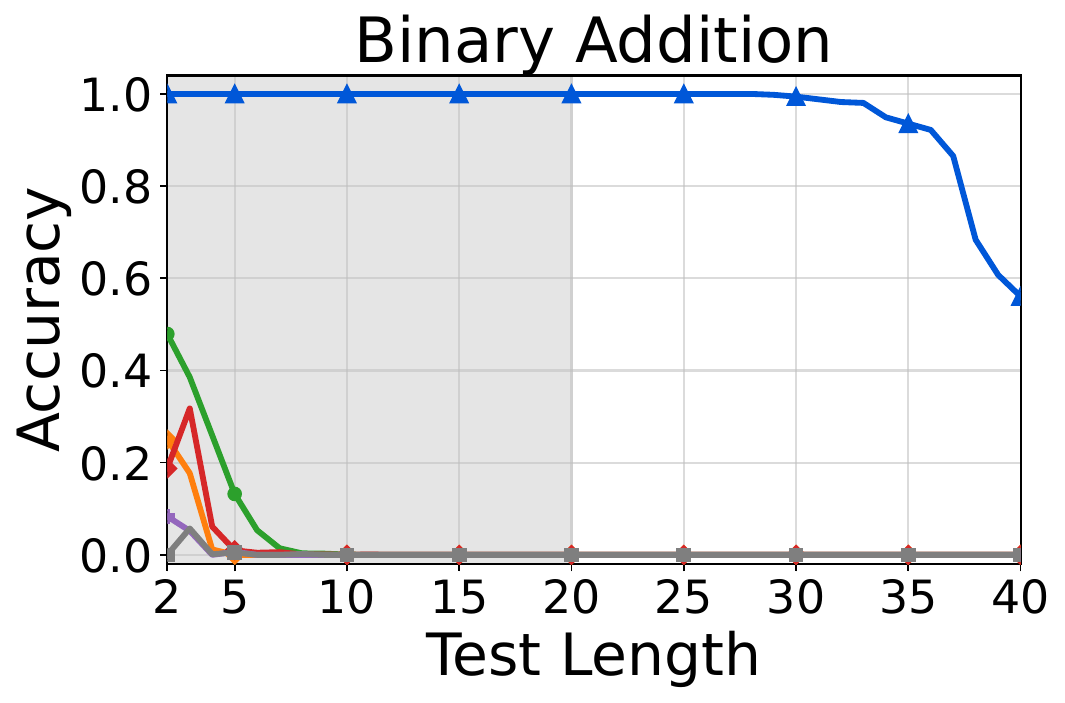}
    \includegraphics[width=0.9\linewidth]
        {figures/accuracy/final_accuracy_legend_horizontal.pdf}
    \caption{Length generalization on Bidirectional Copy (left) and Binary
    Addition (right) with auxiliary pointer supervision.}
    \label{fig:advanced_task_results}
\end{figure}

\paragraph{Overview and results}
We further evaluate whether PoFormer can compose more complex pointer
behaviors. In \textbf{Bidirectional Copy}, a single pointer head must encode
both forward and backward traversal within shared query--key projections and
select between them from an input command. \textbf{Binary Addition} instead
requires two synchronized pointers to scan the operands right-to-left while
the recurrent controller maintains the carry state. Complete task formats and architectural configurations are given below. In preliminary experiments, we found that the task objective alone was
insufficient for the model to learn the correct addressing policies on these
advanced tasks. We therefore construct a \prasp{} program for each task and
translate its symbolic execution trace into target pointer trajectories used
as auxiliary supervision. Let
\(j_{t}^{(\ell,h),*}\) be the target address for head \(h\) in layer \(\ell\)
at step \(t\), and let \(a_{j,h}^{t,\ell}\) be its attention distribution.
The supervised tuples form $\mathcal{I}_{\mathrm{ptr}}$; the task loss
is $\mathcal{L}_{\mathrm{task}}=\mathcal{L}_{\mathrm{CE}}$. We optimize
\begin{equation}
    \mathcal{L}
    =
    \mathcal{L}_{\mathrm{task}}
    -
    \frac{\lambda_{\mathrm{ptr}}}
         {|\mathcal{I}_{\mathrm{ptr}}|}
    \sum_{(t,\ell,h)\in\mathcal{I}_{\mathrm{ptr}}}
    \log a_{j_t^{(\ell,h),*},h}^{t,\ell}.
    \label{eq:experimental_pointer_loss}
\end{equation}
This auxiliary loss supervises only the accessed addresses; output values,
state transitions, and termination remain learned from the task objective. As shown in Figure~\ref{fig:advanced_task_results}, PoFormer achieves perfect ID accuracy on both tasks. Bidirectional Copy remains nearly
perfect up to approximately \(2.75\times\) the maximum training length, while
Binary Addition generalizes strongly up to approximately \(1.75\times\).

\paragraph{Bidirectional Copy}
The input consists of a content sequence followed by a direction command:

\begin{center}
\begin{adjustbox}{max width=\linewidth}
\setlength{\tabcolsep}{3pt}
\renewcommand{\arraystretch}{1}
\small
\ttfamily
\begin{NiceTabular}{*{7}{c}}[hvlines]
<bos> & $x_1$ & $x_2$ & $\cdots$ & $x_n$ & <sep> & <fwd|bwd>
\end{NiceTabular}
\end{adjustbox}
\end{center}

The command token $u$ belongs to
\(\{\texttt{<fwd>},\texttt{<bwd>}\}\) and simultaneously serves as the
recurrent controller token. The target is

\begin{equation}
    y^*
    =
    \begin{cases}
        (x_1,\ldots,x_n,\eos),
        & u=\texttt{<fwd>},\\
        (x_n,\ldots,x_1,\eos),
        & u=\texttt{<bwd>}.
    \end{cases}
\end{equation}

We use a two-layer, two-head PoFormer containing one pointer head and its
corresponding slave head. Hence, the same pointer head must represent both
transitions
\begin{equation}
    p_{t+1}=p_t+1
    \quad\text{and}\quad
    p_{t+1}=p_t-1
\end{equation}
within shared query--key projections and select between them according to the
controller command. The model performs \(T=n+1\) decoding steps, including the
final \texttt{<eos>} prediction.

Index \texttt{<bos>} by \(0\), the content tokens by \(1,\ldots,n\), and
\texttt{<sep>} by \(n+1\). At output checkpoint $m$ ($m=t+1$ for $k=1$),
the P-RASP program produces the forward targets
\begin{equation}
    j_m^{*,\mathrm{fwd}}
    =
    \begin{cases}
        m, & 1\leq m\leq n,\\
        n+1, & m=n+1,
    \end{cases}
    \label{eq:bidir_forward_targets}
\end{equation}
and the backward targets
\begin{equation}
    j_m^{*,\mathrm{bwd}}
    =
    \begin{cases}
        n-m+1, & 1\leq m\leq n,\\
        0, & m=n+1.
    \end{cases}
    \label{eq:bidir_backward_targets}
\end{equation}
Thus, the same supervised pointer head follows opposite trajectories depending
on the input command, terminating at \texttt{<sep>} in the forward case and
\texttt{<bos>} in the backward case.

\paragraph{Binary Addition}
The input contains two \(n\)-bit binary numbers in most-significant-bit-first
order:

\begin{center}
\begin{adjustbox}{max width=\linewidth}
\setlength{\tabcolsep}{3pt}
\renewcommand{\arraystretch}{1}
\scriptsize
\ttfamily
\begin{NiceTabular}{*{12}{c}}[hvlines]
<bos> & $x_1$ & $x_2$ & $\cdots$ & $x_n$
& + & $y_1$ & $y_2$ & $\cdots$ & $y_n$
& <sep> & <bot>
\end{NiceTabular}
\end{adjustbox}
\end{center}

The output contains \(n+1\) sum bits in least-significant-bit-first order,
followed by \texttt{<eos>}:
\begin{equation}
    y^*
    =
    (z_1,z_2,\ldots,z_{n+1},\texttt{<eos>}).
\end{equation}
The additional bit represents a possible final carry. The model therefore
performs \(T=n+2\) decoding steps.

We use a two-layer, four-head PoFormer containing two pointer heads and their
corresponding slave heads. Pointer \(p_t^{(x)}\) addresses the current bit of
the first operand, pointer \(p_t^{(y)}\) addresses the corresponding bit of the
second operand, and the recurrent controller stores the carry bit \(b_t\). During
the arithmetic steps,
\begin{equation}
    p_{t+1}^{(x)}=p_t^{(x)}-1,
    \qquad
    p_{t+1}^{(y)}=p_t^{(y)}-1.
\end{equation}

Index \texttt{<bos>} by \(0\), \(x_i\) by \(i\), the separator \(+\) by
\(n+1\), and \(y_i\) by \(n+1+i\). At output checkpoint $m=t+1$,
the logical operand-read targets for $1\leq m\leq n$ are
\begin{equation}
    j_m^{(x),*}=n-m+1,
    \qquad
    j_m^{(y),*}=2n-m+2.
    \label{eq:addition_operand_targets}
\end{equation}
Thus, the two pointers begin at \(x_n\) and \(y_n\) and move synchronously
toward \(x_1\) and \(y_1\). The P-RASP trace additionally specifies the
layer-specific initialization and boundary positions used for the final carry
and termination steps.

\begin{figure}[t]
    \centering
    \includegraphics[width=0.63\linewidth,trim=80bp 0bp 65bp 0bp,clip]
        {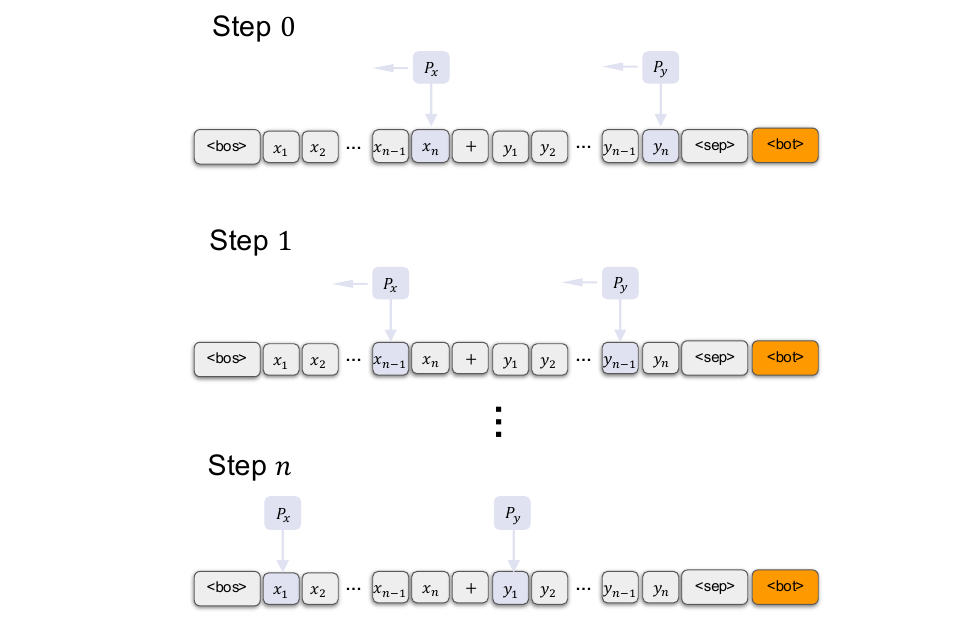}
    \caption{Dual-pointer execution of Binary Addition. The two pointers scan
    the operands synchronously from right to left, while the recurrent
    controller maintains the carry and emits the sum in reverse digit order.}
    \label{fig:binary_addition_pointer}
\end{figure}

\paragraph{Pointer-supervision objective}
Let \(a_{j,h}^{t,\ell}\) denote the attention probability assigned to
position \(j\) by pointer head \(h\) in layer \(\ell\) at recurrent step \(t\),
and let \(j_t^{(\ell,h),*}\) be the corresponding target obtained from the
P-RASP trace. The supervised tuples form the set
\(\mathcal{I}_{\mathrm{ptr}}\), and the auxiliary objective is
\begin{equation}
    \mathcal{L}_{\mathrm{ptr}}
    =
    -\frac{1}{|\mathcal{I}_{\mathrm{ptr}}|}
    \sum_{(t,\ell,h)\in\mathcal{I}_{\mathrm{ptr}}}
    \log a_{j_t^{(\ell,h),*},h}^{t,\ell}.
\end{equation}
The full objective is
\begin{equation}
    \mathcal{L}
    =
    \mathcal{L}_{\mathrm{task}}
    +
    \lambda_{\mathrm{ptr}}\mathcal{L}_{\mathrm{ptr}}.
\end{equation}

For both advanced tasks, we use $\lambda_{\mathrm{ptr}}=0.3$. Pointer
supervision is applied exclusively to pointer heads and is imposed at every
layer and every recurrent step, i.e., $\mathcal{I}_{\mathrm{ptr}}$ contains
all $(t,\ell,h)$ for which $h$ is a pointer head. For Bidirectional Copy, the
target trajectory is conditioned on the input command. With \texttt{<fwd>},
the pointer follows the same left-to-right trajectory as in Duplicate-Token
Copy; with \texttt{<bwd>}, it follows the same right-to-left trajectory as in
Reverse. For Binary Addition, the two pointer heads are assigned to the first
and second operands, respectively, with layer-specific supervision. At
recurrent step $t=0$, the layer-0 pointers target the two separator positions
\texttt{+} and \texttt{<sep>}; the corresponding layer-1 targets are one
position to the left, namely the least-significant bits $x_n$ and $y_n$. For
every subsequent recurrent step, the layer-0 targets shift one position to the
left, while the layer-1 targets retain the addresses produced by layer 0.
Thus, the auxiliary loss directly supervises only address selection.
Output-token prediction, carry computation, controller-state transitions, and
termination remain governed solely by $\mathcal{L}_{\mathrm{task}}$.

\subsection{Additional Attention Maps and Failure Cases}
\label{app:additional_attention_maps}

\begin{figure}[t]
    \centering
    \setlength{\tabcolsep}{2pt}
    \renewcommand{\arraystretch}{1.05}
    \scriptsize
    \begin{tabular}{c@{\hspace{2pt}}cc}
        & \textbf{Layer 0} & \textbf{Layer 1} \\

        \raisebox{3.5em}{\rotatebox{90}{Copy (ID)}}
        &
        \includegraphics[width=0.42\linewidth]
            {figures/attention_maps/repeated_copy_L60_layer_0.pdf}
        &
        \includegraphics[width=0.42\linewidth]
            {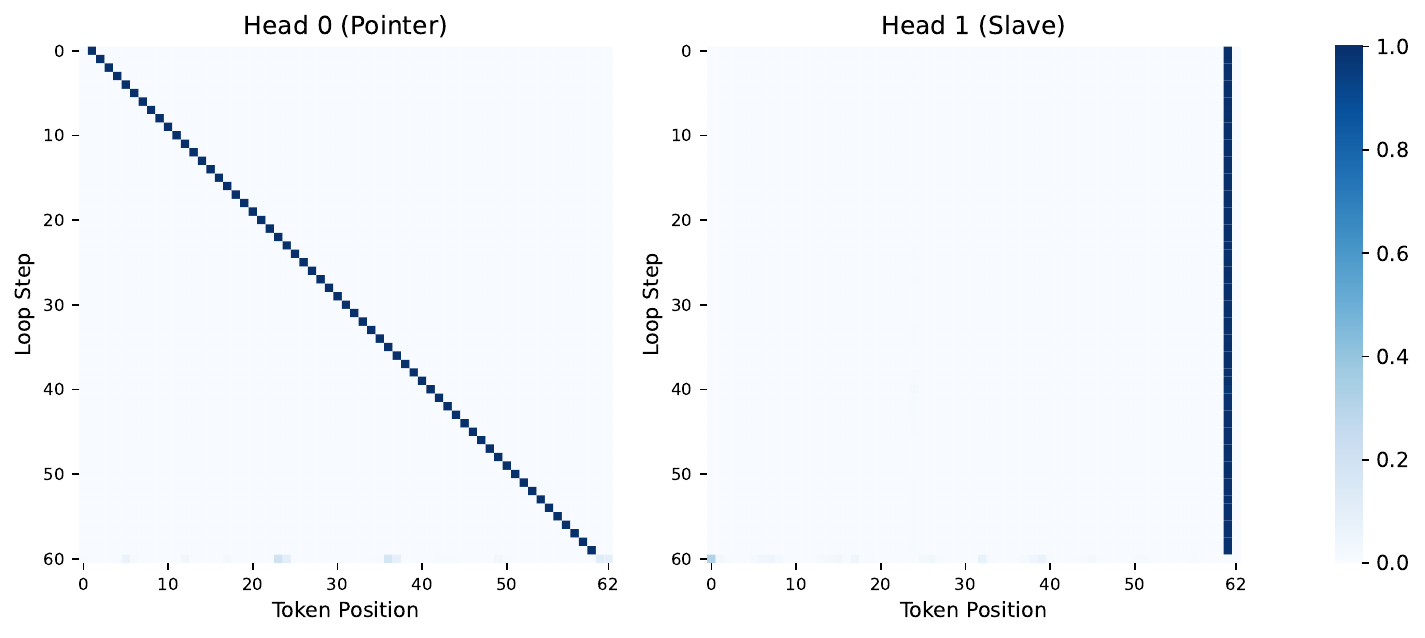}
        \\

        \raisebox{3em}{\rotatebox{90}{Copy (OOD)}}
        &
        \includegraphics[width=0.42\linewidth]
            {figures/attention_maps/repeated_copy_L100_layer_0.pdf}
        &
        \includegraphics[width=0.42\linewidth]
            {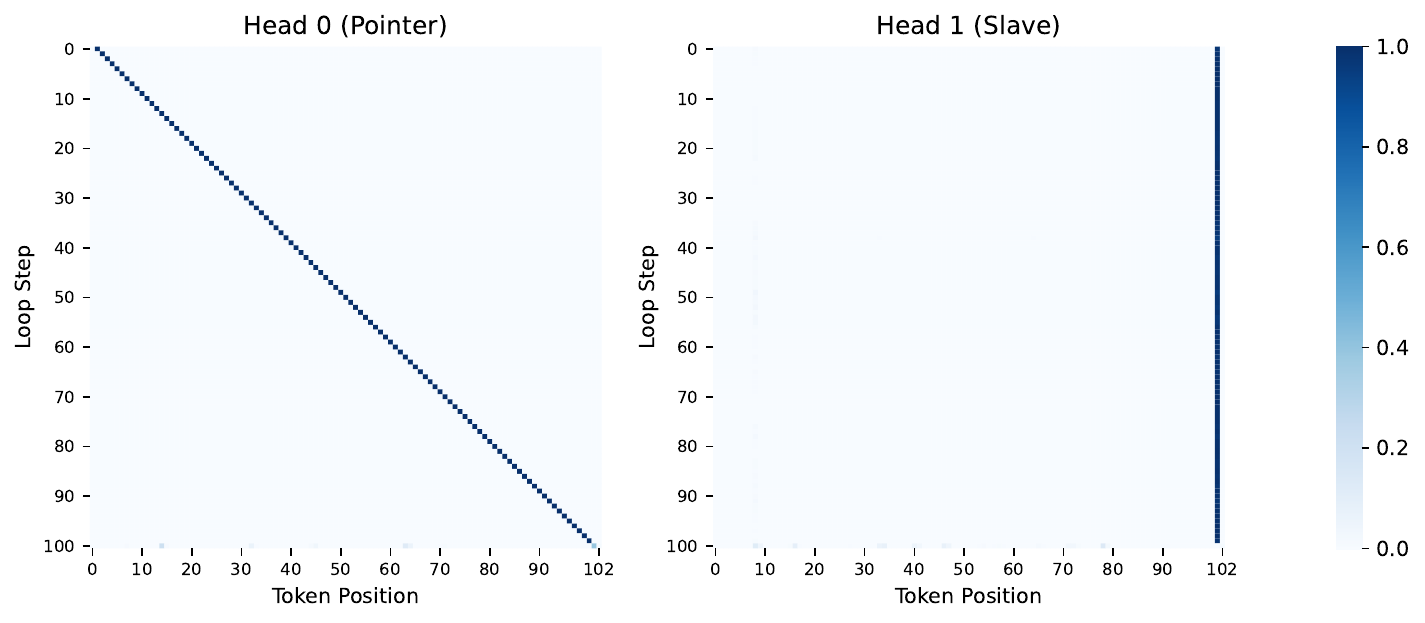}
        \\

        \raisebox{3em}{\rotatebox{90}{Reverse (ID)}}
        &
        \includegraphics[width=0.42\linewidth]
            {figures/attention_maps/reverse_L60_layer_0.pdf}
        &
        \includegraphics[width=0.42\linewidth]
            {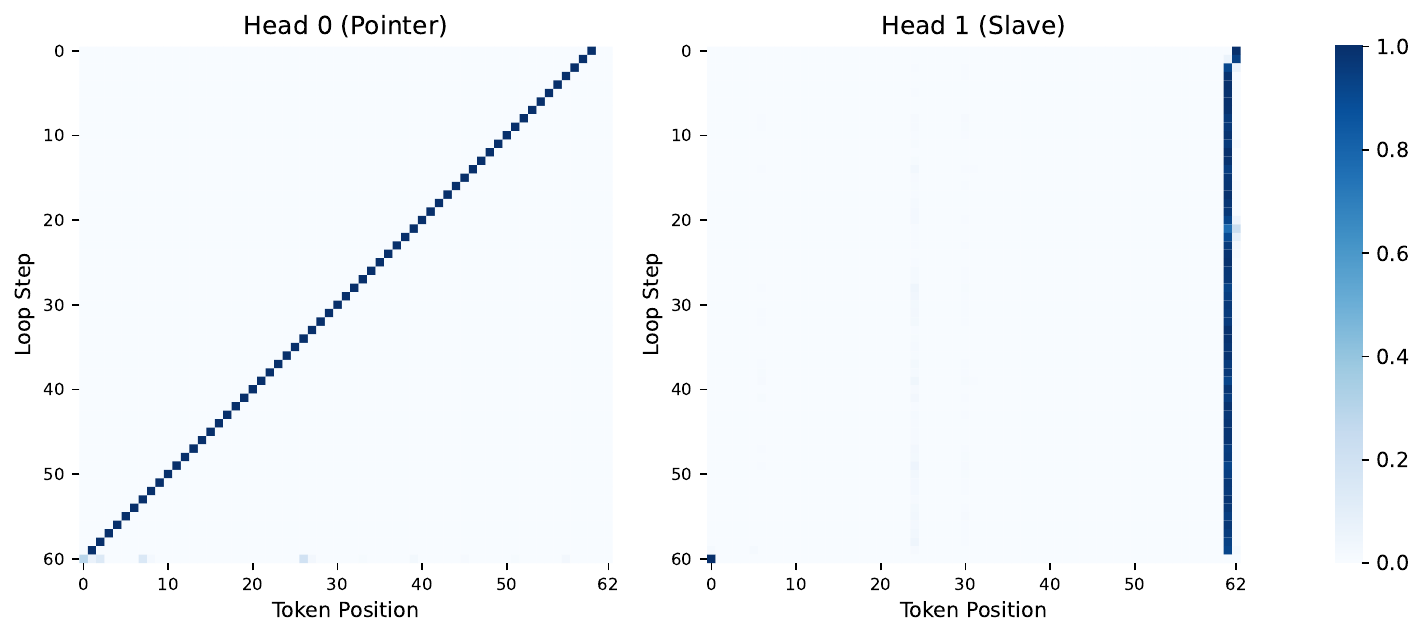}
        \\

        \raisebox{2em}{\rotatebox{90}{Reverse (OOD)}}
        &
        \includegraphics[width=0.42\linewidth]
            {figures/attention_maps/reverse_L100_layer_0.pdf}
        &
        \includegraphics[width=0.42\linewidth]
            {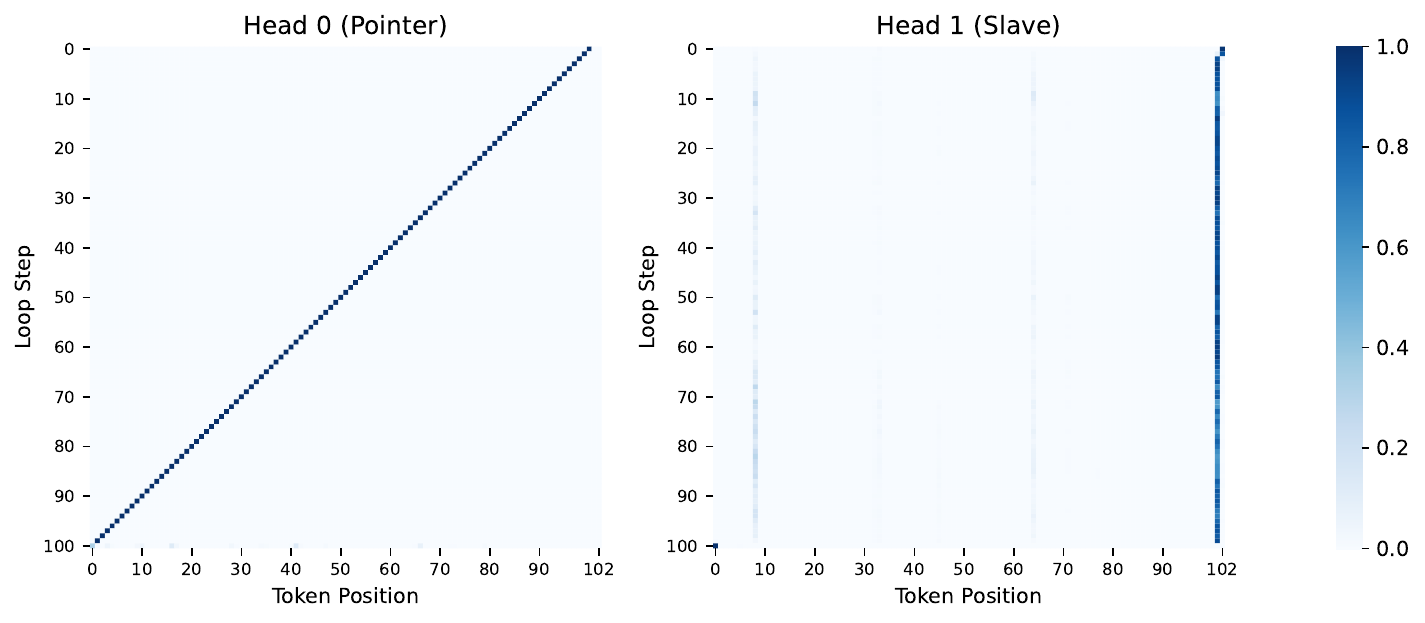}
    \end{tabular}
    \caption{Layer-wise pointer-attention maps for Duplicate-Token Copy and Reverse.
    ID examples have length \(L=60\), while OOD examples have length \(L=100\).
    The forward and backward diagonal trajectories remain stable outside the
    training-length range.}
    \label{fig:additional_attention_maps}
\end{figure}

\paragraph{Learned pointer trajectories}
To determine whether PoFormer solves the traversal tasks through the intended
address dynamics, we inspect its pointer-attention maps.
Figure~\ref{fig:additional_attention_maps} shows both layers of the trained
models on Duplicate-Token Copy and Reverse. These tasks isolate the two directions of
local traversal: Duplicate-Token Copy requires a left-to-right scan, whereas Reverse
requires a right-to-left scan.

The resulting attention maps exhibit clean diagonal trajectories. For Duplicate-Token Copy, the active address advances in the natural input order, corresponding to
the transition
\begin{equation}
    p_{t+1}=p_t+1.
\end{equation}
Reverse exhibits the opposite diagonal, corresponding to
\begin{equation}
    p_{t+1}=p_t-1.
\end{equation}
Importantly, these structures remain visible at the OOD length \(L=100\).
Their persistence beyond the training range supports the \prasp{}
interpretation in Section~\ref{subsec:prasp}: PoFormer learns an extrapolatable
relative address transition rather than a lookup rule tied to the input lengths
observed during training.

\begin{figure}[t]
    \centering
    \includegraphics[width=\linewidth]
        {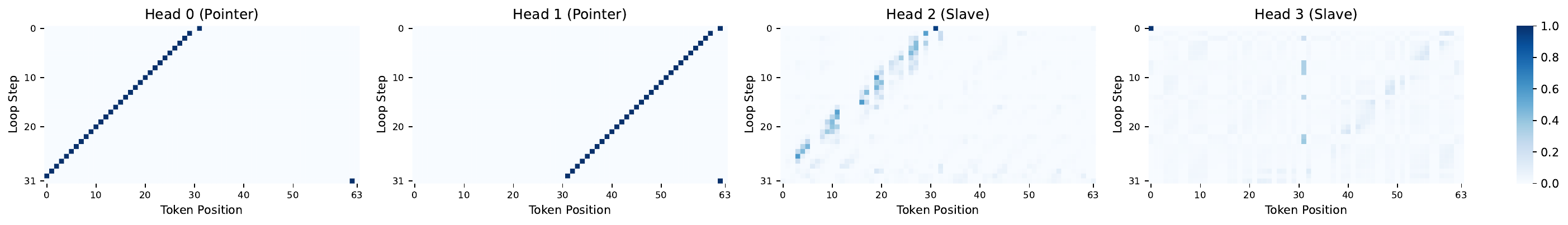}

    \includegraphics[width=\linewidth]
        {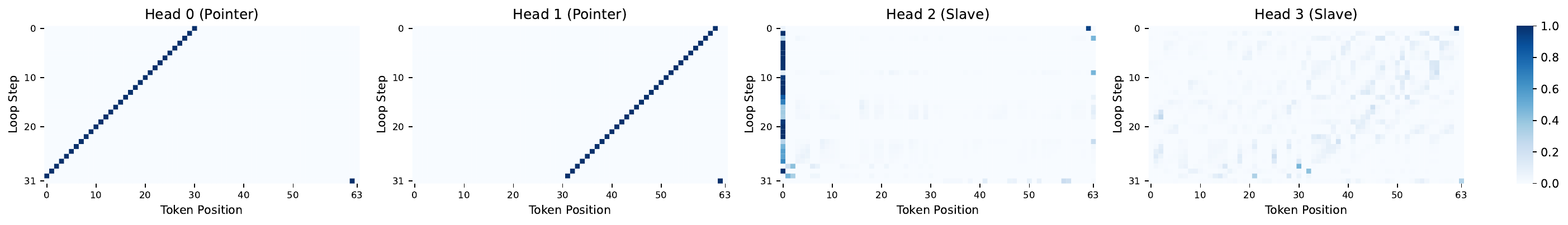}
    \caption{Pointer-attention maps for Binary Addition at \(L=30\).
    The two pointer-head trajectories correspond to the two operands and move
    synchronously from right to left. Top: Layer 0; bottom: Layer 1.}
    \label{fig:binary_addition_attention_map}
\end{figure}

\paragraph{Multi-pointer behavior on Binary Addition}
Figure~\ref{fig:binary_addition_attention_map} shows the pointer trajectories
learned with auxiliary supervision. The two pointer channels track the
corresponding operands from right to left across both layers, consistent with
the symbolic \prasp{} trace. Meanwhile, the controller combines the retrieved
bits with its recurrent carry state to produce the output sequence.

\paragraph{Accumulation of local output errors}
\textbf{Unique Set} exhibits a related but less state-sensitive failure mode. PoFormer
typically identifies the correct unique elements, but occasional duplicate
decisions or ordering errors invalidate the complete sequence under exact
match. This is reflected by the large gap between its average OOD exact-match
accuracy (\(45.1\%\)), step accuracy (\(97.3\%\)), and bag-level F1
(\(98.8\%\)). At \(L=120\), exact match is nearly zero while step accuracy and
bag-level F1 remain \(92.0\%\) and \(95.6\%\), respectively. Thus, the model
continues to recover most target elements, but the strict sequence-level
metric amplifies sparse local errors as the execution horizon grows.

\subsection{Language Modeling Compatibility}
\label{app:language_modeling_details}

\label{subsec:language_modeling}
\subsubsection{Compatibility Results}

We test whether introducing pointer attention degrades general
language-modeling capability. This variant is a fixed-depth causal decoder:
each layer executes once per forward pass, and pointer states update across
layers without the controller-only recurrence used in the algorithmic tasks. We compare matched 0.6B-parameter Standard and
PoFormer language models, each pretrained for 12B tokens on FineWeb-Edu \citep{penedo2024the} with a
context length of 2,048. We evaluate pretraining perplexity and three
long-context QA tasks from RULER \citep{hsieh2024ruler} and SCROLLS
\citep{shaham-etal-2022-scrolls}, using the same instruction- and task-fine-tuning
pipeline for both.

\begin{table}[t]
    \centering
    \caption{Long-context QA results at 0.6B parameters. Context denotes the
    maximum evaluation sequence length; all results report token F1($\uparrow$).}
    \label{tab:language_modeling_results}
    \setlength{\tabcolsep}{3pt}
    \renewcommand{\arraystretch}{1.05}
    \small
    \begin{tabular}{lccc}
        \toprule
        \textbf{Task} &
        \textbf{Context} &
        \textbf{Standard} &
        \textbf{PoFormer} \\
        \midrule
        RULER QA-2       & 4K  & 0.249 & \textbf{0.268} \\
        SCROLLS Qasper   & 8K  & \textbf{0.110} & 0.107 \\
        SCROLLS QuALITY  & 16K & 0.393 & \textbf{0.397} \\
        \bottomrule
    \end{tabular}
\end{table}

PoFormer nearly matches the Standard model in validation perplexity (11.72 versus 11.69) and achieves comparable performance across the evaluated 4K--16K context lengths, with small mixed differences. Overall, introducing pointer attention causes no material degradation in either next-token modeling or the evaluated long-context QA tasks. We view this experiment as a compatibility check rather than evidence of improved natural-language length generalization: it shows that explicit pointer states can be incorporated into a standard language model without substantially compromising its conventional modeling capabilities. The following sections describe the model, pretraining, and fine-tuning configurations.

\subsubsection{Model and Training Details}

\begin{figure}[t]
    \centering
    \includegraphics[width=0.68\linewidth]
        {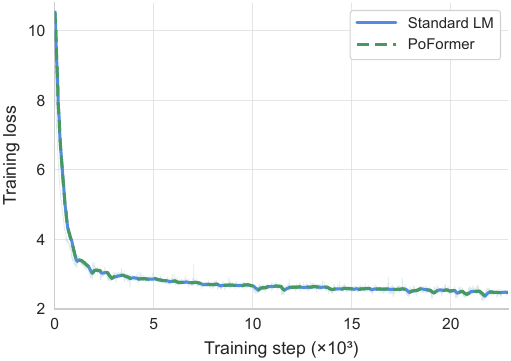}
    \caption{
    Pretraining loss of the matched 0.6B Standard LM and PoFormer. Thick
    curves show an exponential moving average over 120 logged points; faint
    curves show the raw measurements.
    }
    \label{fig:language_modeling_loss}
\end{figure}

Both 0.6B models use a GPT-2-style decoder-only architecture with 28 layers,
16 attention heads per layer, hidden dimension 1,024, and feed-forward
dimension 4,096. In PoFormer, four of the 16 attention heads in each layer are
designated as pointer heads, while the remaining 12 retain standard attention;
the Standard LM uses conventional attention for all 16 heads. Both models are
pretrained from scratch on FineWeb-Edu \citep{penedo2024the} using the standard
next-token-prediction objective. Their pretraining hyperparameters are
summarized in Table~\ref{tab:lm_pretraining_config}.
Pretraining required a total of \(387.6\) 80GB A100 GPU-hours.
Figure~\ref{fig:language_modeling_loss} shows that the Standard LM and PoFormer
follow nearly identical optimization trajectories throughout pretraining,
consistent with their similar validation perplexities of \(11.69\) and
\(11.72\), respectively.

\begin{table}[t]
    \centering
    \caption{Pretraining configuration shared by the Standard LM and PoFormer.}
    \label{tab:lm_pretraining_config}
    \small
    \setlength{\tabcolsep}{6pt}
    \renewcommand{\arraystretch}{1.05}
    \begin{tabular}{lc}
        \toprule
        \textbf{Hyperparameter} & \textbf{Value} \\
        \midrule
        Sequence length                & 2,048 \\
        Micro-batch size               & 8 sequences \\
        Global batch size              & 524,288 tokens \\
        Peak learning rate             & \(3\times10^{-4}\) \\
        Minimum learning rate          & \(1\times10^{-4}\) \\
        Warmup fraction                & \(2\%\) \\
        Plateau fraction               & \(83\%\) \\
        RoPE base                      & \(10^6\) \\
        \bottomrule
    \end{tabular}
\end{table}

Downstream evaluation follows the same instruction-tuning and task-specific
fine-tuning pipeline for both architectures. RULER QA-2 uses a maximum sequence
length of 4,096, while SCROLLS Qasper and QuALITY use maximum lengths of 8,192
and 16,384, respectively.

We apply the same two-stage fine-tuning protocol to both architectures. Each
model is first instruction-tuned for three epochs on
\textit{databricks-dolly-15k} \citep{DatabricksBlog2023DollyV2} and subsequently
fine-tuned for three epochs on 2,000 training examples from each downstream benchmark. In both stages, the objective is computed only over target response
tokens.

All fine-tuning runs use AdamW with
\(\beta_1=0.9\), \(\beta_2=0.95\), learning rate \(10^{-5}\), weight decay
\(0.01\), and an effective batch size of 16. The learning rate is linearly
warmed up over the first \(5\%\) of optimization steps and then decayed
according to a cosine schedule. We clip the gradient norm at \(1.0\) and use
BF16 mixed-precision training with gradient checkpointing. At evaluation time,
responses are generated using greedy decoding with a maximum generation length
of 64 tokens. The Standard LM and PoFormer use identical data splits,
optimization settings, and decoding configurations.

\clearpage
\section{Additional Statements}

\subsection{AI Use Statement}

We used generative AI tools to assist with manuscript writing and editing,
mathematical exposition, code implementation and debugging, and scientific
plotting. All AI-assisted text, proofs, code, figures, and citations were
reviewed and verified by the authors; reported results were produced by our
experiments rather than generated by AI. We take full responsibility for the
final content of this work.

\subsection{Reproducibility Statement}

To facilitate reproducibility, the main paper and appendices provide detailed
specifications of the model architectures, training and evaluation protocols,
and hyperparameter settings used in our experiments. The appendices additionally
document the task-generation procedures and experimental configurations. The
anonymized supplementary material includes the core source code for implementing
the models and reproducing the main training and evaluation experiments.

\end{document}